\documentclass[11pt]{article}

\usepackage[preprint]{acl}

\usepackage{times}
\usepackage{latexsym}
\usepackage{tcolorbox}
\usepackage{algorithm}
\usepackage{amsmath}
\usepackage{amssymb}
\usepackage{algpseudocode}
\usepackage{alltt}

\usepackage{placeins}
\usepackage{dblfloatfix} 

\newtcolorbox{dialoguebox}[2][]{colback=white,colframe=gray!75!black,fonttitle=\bfseries,title=#2,#1}

\usepackage{bbm}
\usepackage{booktabs}
\usepackage[table]{xcolor}
\usepackage{arydshln}
\tcbuselibrary{skins,breakable}

\usepackage[T1]{fontenc}

\usepackage[utf8]{inputenc}

\usepackage{microtype}

\usepackage{inconsolata}

\usepackage{graphicx}

\newcommand{\name}{\texttt{ProPHA}}

\title{Training Health Agents for Proactive User Understanding}

\author{
 \textbf{Leena Mathur\textsuperscript{1}}\thanks{Work done as a Student Researcher at Google DeepMind},
 \textbf{Konstantina Christakopoulou\textsuperscript{2}},
 \textbf{Taedong Yun\textsuperscript{2}},
 \textbf{David Barrett\textsuperscript{2}},
\\
 \textbf{Isaac Galatzer-Levy\textsuperscript{2}},
 \textbf{John Canny\textsuperscript{2}},
 \textbf{Arthur Gretton\textsuperscript{2}},
 \textbf{Maja J Matarić\textsuperscript{2}}
\\
\\
 \textsuperscript{1}Carnegie Mellon University,
 \textsuperscript{2}Google DeepMind
\\
}

\begin{document}
\maketitle
\begin{abstract}
Interactive AI agents that support human well-being must accurately and efficiently build an understanding of each user's health context, including their goals, needs, and concerns. While current agents excel at being perceived as empathetic, they often fail to \textit{proactively} gather information to understand users' health contexts. 
This paper introduces \name, a reinforcement learning method for training health agents to proactively understand users during multi-turn dialogue interactions, with rewards that balance information gathering about users with adherence to best practices for clinical communication. 
We ground our experiments in the domain of sleep health, with a health agent attempting to understand users' sleep concerns. 
Small open-source models trained with \name\ can exhibit improvements in information gathering ability by up to 16.6 percentage points, while maintaining strong conversational abilities. We use \name\ to contribute insights for training health agents to support human well-being. 

\end{abstract}

\section{Introduction}
\label{sec:intro}

Advancements in artificial intelligence (AI) and large language model (LLM) agents with both medical domain knowledge and natural language interaction abilities have transformed how people use technology to support their everyday wellness. Millions of people now regularly interact with AI for health and well-being support, supplementing traditional visits with clinicians that are often sparse, time-constrained, and expensive \cite{raynes2026americans, info:doi/10.2196/75648}. This shift has led to AI systems being used as \textit{personal health agents} (PHAs), often taking the role of a coach that guides users to achieve their personal health goals \cite{chen2024advancing, Heydari2026}. 

To effectively and responsibly support users, a PHA must \textit{proactively} gather relevant health information from users, in order to build an accurate understanding of each user's health context, much as a human clinician or wellness coach would do. Healthcare professionals are trained in active inquiry and motivational interviewing strategies to build rapport while bridging information gaps  \cite{mccarley2009patient,miller2012motivational,pashak2022build}. However, while language agents excel at being perceived as empathetic  \cite{10.1001/jamainternmed.2023.1838, ovsyannikova2025third}, they typically act as passive listeners. Agents tend to presume that common ground with users already exists, instead of taking initiative to understand users \cite{shaikh2024grounding, mathur-etal-2024-advancing}. Failing to gather necessary information can limit a PHA's ability to help a user achieve their health goals. 

Training health agents to overcome passivity and \textit{proactively} understand users requires agents to navigate tradeoffs among conversational strategies \cite{3780338.3783014, huang-etal-2025-teaching}. Learning how to ask questions while maintaining dialogue quality is challenging and, in health domains, faces data scarcity constraints. Real-world clinical dialogue logs are confidential and rarely contain annotations to supervise PHAs in learning active inquiry. To handle data constraints, recent works have demonstrated the potential for creating synthetic LLM-driven simulations of patients, a scalable proxy for human interaction data \cite{park2023generative, schmidgall2026agentclinic}, 
with simulated patient behaviors grounded in real-world personas \cite{yun-etal-2025-sleepless,schlager2026patients}. 

Building on this simulation paradigm, we introduce the \textbf{Proactive Personal Health Agent} (\textbf{\name}) framework, a reinforcement learning (RL) method that trains  health agents to proactively gather relevant health information from users during interactions. Within \name, a trainable health \texttt{Coach} agent interacts with simulated \texttt{User} agents with personas grounded in real-world user profiles; we anchor our experiments in the context of real users with well-being concerns about sleep health. We use \name\ to study reward signals for optimizing policies that balance information gathering about users while adhering to best practices for patient-centered communication. Through automated metrics, human evaluation, and analysis of PHA conversational strategies, we demonstrate that small open-source models trained with \name\ can move beyond passive listening to proactively understand users, with success rates increasing by up to 16.6 percentage points. We find that training PHAs with sparse session-level rewards achieves comparable performance to dense turn-level feedback, while requiring substantially less compute. We find that human evaluators rate competence in \texttt{Coach} agents based on the agent's surface-level conversational traits, rather than their information-gathering efficacy. Our paper demonstrates the potential of interactive RL and simulation to train future PHAs to proactively understand and support users.

\section{Related Works}
\label{sec:related_works}

\subsection{Health Agents and User Understanding}
\label{subsec:information_elicitation}

The challenge of building health agents that have the ability to understand users has been studied for decades \cite{SHORTLIFFE1975303, haas1980approach, feigenbaum1980knowledge}. Information gathering involves a task-oriented setting in which agents aim to uncover information required to achieve a goal. Task-oriented dialogue systems have modeled a user's clinical goals \cite{BICKMORE2006556} and queried user attributes to reduce entropy about user profiles \cite{makarova2024learning}. Existing works on information gathering by health agents have focused on extracting symptoms and asking questions for diagnostic triage \cite{Tu2025Towards, li2024mediq, li2025alfa}. PHAs engaging in preventative healthcare and lifestyle coaching must go beyond these previously studied diagnostic domains to understand the user's \textit{behavioral health}, spanning goals, socioemotional lifestyle factors, motivations, and barriers to achieving goals. Prior works have demonstrated that PHAs can be prompted to maintain beliefs about users \cite{christakopoulou2024agents}.  \name\ builds upon prior work by exploring how RL can train PHAs to proactively understand a user's health context.  

\subsection{Simulating User Personas}
\label{subsec:user_personas}

Simulating human behavior with LLM agents has emerged as a scalable paradigm for evaluating and training health AI systems, while reducing risks to safety and privacy \cite{park2023generative, Tu2025Towards,schmidgall2026agentclinic}. 
Recent works such as ResidencyRL \cite{liévin2026residencyrlreinforcementlearningsimulated} have built RL environments that train agents in simulated interactions to improve their clinical decision-making abilities. Adapting user simulation to health and lifestyle coaching domains requires moving beyond generic LLM personas, which can lack situated knowledge and fail to engage in realistic human behaviors \cite{zhou2026mind, cheng2026measuring}. 

To improve user simulations \cite{ni-etal-2026-survey, NEURIPS2025_4c914438}, recent works have created synthetic users grounded in real-world human data. For example, researchers have used LifeSnaps \cite{yfantidou2022lifesnaps}, a longitudinal dataset with participant demographics, health concerns, and physiological metrics, to create high-fidelity LLM simulations of users \cite{yun-etal-2025-sleepless}. \name\ builds upon advances in RL and user simulation to train PHAs for proactive user understanding.

\subsection{Clinical Communication}
\label{subsec:active_inquiry}

When healthcare providers and wellness coaches meet patients for the first time, understanding a patient's health context requires information gathering in a constrained amount of time. Healthcare communication frameworks establish that high-quality interactions require balancing qualitative factors such as rapport and empathy with clinical objectives \cite{makoul2001segue, kurtz2002doctor,king2013best}. While LLMs can be perceived as empathetic  \cite{10.1001/jamainternmed.2023.1838, lee2024large}, language agents frequently exhibit sycophancy and an inability to bridge information gaps with users \cite{shaikh-etal-2025-navigating, ye2026counts}. Recent work has used clinically-verifiable rubrics to evaluate PHAs \cite{zhang2026rubricstreescalableevolvingopenended}. In \name, we use rubrics derived from best practices in patient-centered communication \cite{king2013best} to train PHAs that balance communication skills with information gathering ability. 

\section{\name\ Methodology}
\label{sec:methodology}

We introduce \name, an RL framework with a simulation environment that trains a \texttt{Coach} agent to proactively understand a \texttt{User}'s health context. We formalize the interaction task and assumptions (\S \ref{subsec:formalization}), define the rewards (\S \ref{subsec:rewards}), and describe the training and policy optimization (\S \ref{subsec:ppo}). We then describe the \name\ simulation environment that operationalizes these dynamics to train PHAs (\S \ref{subsec:sim}). 

\subsection{Task Formalization}
\label{subsec:formalization}

We frame proactive user understanding as a finite-horizon partially observable Markov Decision Process (POMDP) \cite{kaelbling1998planning}. We use an undiscounted formulation so that information gathered at any turn can contribute equally towards \texttt{User} understanding. 
Each \texttt{User} has a hidden ground truth $G$, spanning health concerns, goals, motivations, and barriers to achieving goals. $G$ is stationary throughout the dialogue ($G_t = G_{t-1}$). The environment state after turn $t$ is denoted as $X_t$:
\begin{equation*}
X_t = (G, H_t, B_t)
\end{equation*}
where $H_t$ is the dialogue history through turn $t$, and $B_t$ is the \texttt{Coach}'s belief state that tracks health context disclosed by the \texttt{User}. $G$ is unobserved by the \texttt{Coach} policy $\pi_\theta$, making $X_t$ partially observable. Therefore, the \texttt{Coach} interacts with the environment over observable states, actions, transition dynamics, and rewards, denoted by $(\mathcal{S}, \mathcal{A}, \mathcal{P}, \mathcal{R})$. At turn $t$, the \texttt{Coach} policy $\pi_\theta$ conditions its action on the observable state $S_t = (H_{t-1}, B_{t-1}) \in \mathcal{S}$, building on belief state tracking paradigms for PHAs \cite{christakopoulou2024agents}. The \texttt{Coach}'s action $u_t \in \mathcal{A}$ at turn $t$ corresponds to an autoregressively generated utterance, following standard dialogue RL \cite{Ramamurthy2022IsRL}. As LLMs can struggle with multi-turn state tracking \cite{sclar2025explore, ICLR2026_59f6421e}, including $B_{t-1}$ in $S_t$ decouples belief state tracking about the \texttt{User} from utterance generation, allowing $\pi_\theta$ to condition actions on its evolving understanding of the user. 

At each turn $t \in \{1, \dots, N\}$, action execution and state transitions proceed as follows:
\begin{align*}
u_t &\sim \pi_\theta(\cdot \mid S_t) && \text{(\texttt{Coach} Action)}\\
U_t &\sim T_{\text{usr}}(\cdot \mid G, H_{t-1}, u_t) && \text{(\texttt{User} Response)} \\
H_t &= (H_{t-1}, u_t, U_t) && \text{(History update)}\\
B_t &\sim T_{\text{belief}}(\cdot \mid B_{t-1}, H_t) && \text{(Belief Update)}
\end{align*}
where $T_{\text{usr}}$ is the user simulator  generating user response $U_t$, history $H_t$ appends turn utterances, and $T_{\text{belief}}$ is the belief state tracker updating $B_t$.

The transition function $\mathcal{P}: \mathcal{S} \times \mathcal{A} \rightarrow \Delta(\mathcal{S})$ and the reward function $\mathcal{R}(S_t, u_t)$ are instantiated by the \name\ environment (\S \ref{subsec:sim}). The overall objective is to learn optimal policy parameters $\theta^*$ for $\pi_\theta$ that maximize expected cumulative return over trajectories $\tau = (S_1, u_1, \dots, S_N, u_N)$:
\begin{equation*}
\theta^* = \arg\max_\theta \mathbb{E}_{\tau \sim (\pi_\theta, \mathcal{P})} \left[ \sum_{t=1}^N \mathcal{R}(S_t, u_t) \right]
\end{equation*}

\subsection{Training Objectives and Rewards}
\label{subsec:rewards}
The \texttt{Coach} must balance multiple objectives to gather relevant information about a \texttt{User} (task success), while upholding patient-centered communication standards (conversation quality). Rewards at the turn level and session level both contribute towards the trajectory return $R(\tau)$:
$$ R(\tau) = \sum_{t=1}^N R_t(S_t, u_t) + R_s(\tau) $$
where $R_t(S_t, u_t)$ represents the turn-level reward $R_t$ elicited at turn $t$, and $R_s(\tau)$ is the session-level task success. \name\ enables experiments that study how these signals influence the \texttt{Coach} policy. 

\paragraph{Turn-Level Reward:} 
At each turn $t$, the \texttt{Coach}'s updated belief state $B_t$ about the \texttt{User} 
(produced by an external \texttt{Belief State Tracker}) is evaluated against a hidden ground-truth \texttt{User} persona $G$. For each field $k \in K$ in $B_t$, an external \texttt{LLM Judge} (part of the environment dynamics, not part of the \texttt{Coach}) generates a similarity score $Sim_k \in [0,1]$ comparing $B_t$ with $G$. The \texttt{LLM Judge} additionally computes a grounding score $Ground_k \in [0,1]$ to verify that  $B_t$ is supported by the dialogue. Belief State Accuracy $A_t$ is the mean across all $K$ fields: $$ A_t = \frac{1}{|K|} \sum_{k \in K} \frac{Sim_k + Ground_k}{2} $$
To reward turn-level belief state refinement, we compute the step-wise increase in $A_t$: $$ R_{t,info} = \max(0, A_t - A_{t-1}) $$  
We define $R_{t,info}$ as a  heuristic reward to capture improvement in \texttt{User} understanding, under the assumption that user understanding in an episode is cumulative. While non-negative clipping can theoretically enable reward cycling, we did not observe reward cycling in practice, per empirical audits discussed in \S \ref{sec:limitations} and Appendix \ref{app:reward_cycling}. 

In parallel, the \texttt{Coach}'s conversational quality ($R_{t,qual}$) is assessed by an \texttt{LLM Judge} with a rubric grounded in best practices for patient-centered communication \cite{king2013best}. $R_{t,qual}$ is computed as the average score across four dimensions: \textit{Fostering the Relationship} (e.g., build rapport), \textit{Gathering Information} (e.g., strategy for active inquiry), \textit{Responding to Emotions} (e.g., express empathy), and \textit{Conversational Pacing} (e.g., keeping a flow that maintains \texttt{User} engagement). All \texttt{LLM Judge} prompts for these Likert-scale dimensions, rated from 1-5 and normalized to a $[0,1]$ interval, are in Appendix \ref{appendix:reward_prompts}. The composite turn reward $R_t$ is defined with weights $w_{info}$ and $w_{qual}$ to balance the $R_{t,info}$ and $R_{t,qual}$ components:
$$ R_t = w_{info} \cdot R_{t,info} + w_{qual} \cdot R_{t,qual} $$

\paragraph{Session-Level Reward:} 
At the end of the episode, a session reward $R_s$ is computed based on the final accuracy $A_N$ of the \texttt{Coach}'s belief state about the \texttt{User}, incentivizing session-level success:
$$ R_s = w_{success} \cdot A_N $$

\subsection{\texttt{Coach} Policy Optimization}
\label{subsec:ppo}
We train the \texttt{Coach} policy $\pi_{\theta}$ using a variant of Proximal Policy Optimization (PPO) \citep{schulman2017proximal} (Algorithm~\ref{alg:training} in Appendix~\ref{subsec:training}), implemented with the Simply RL framework \cite{Liang2025Simply}. To reduce memory overhead and training complexity, we use a critic-free approach that estimates advantages by normalizing sampled trajectory returns across each training batch.  

We optimize the \texttt{Coach} policy at the token level, following standard formulations for training autoregressive language models \cite{ziegler2019fine, hu2025reinforce++}. For an episode of length $L$ and each token index $j \in [1, L]$, we denote $y_j$ as the generated token and $h_j$ as the token's context state. To prevent $\pi_{\theta}$ from degrading and generating unnatural text, we apply a Kullback-Leibler (KL) divergence penalty against the frozen reference policy $\pi_{ref}$. When the full dialogue trajectory $\tau$ is completed, the trajectory return $R(\tau)$ is computed from the reward components in \S \ref{subsec:rewards} and injected at the final token $L$ of the episode. We compute a token-level step reward $\rho_j$ by adding this trajectory reward $R(\tau)$ to the dense KL penalty:
\begin{equation*}
\label{eq:kl_reward}
\begin{split}
\small
\rho_j = -\beta \big( \log \pi_\theta(y_j|h_j) - \log \pi_{ref}(y_j|h_j) \big) \\ + \mathbbm{1}[j=L] \cdot R(\tau)
\end{split}
\end{equation*}
where $\beta$ is the KL coefficient and $\mathbbm{1}[j=L]$ is an indicator function injecting $R(\tau)$ at the final token $L$. We compute the return-to-go $g_{j}$ for each token by reverse-summing the step rewards:
\begin{equation*}
\label{eq:return}
\small
g_j = \sum_{k=j}^L \rho_k
\end{equation*}
Token advantages $\hat{A}_j$ are estimated by standardizing $g_j$ across the training batch:
\begin{equation*}
\label{eq:advantage}
\small
\hat{A}_j = \frac{g_j - \mu_{\text{batch}}(g)}{\sigma_{\text{batch}}(g) + \delta}
\end{equation*}
where $\mu_{\text{batch}}(g)$ and $\sigma_{\text{batch}}(g)$ are the mean and standard deviation of token returns within the batch, and $\delta$ is a small constant for numerical stability.

Policy parameters $\theta$ are updated by minimizing the PPO clipped surrogate objective:
\begin{equation*}
\label{eq:ppo_loss}
\begin{split}
\mathcal{L}_{PPO}(\theta) = &- \mathbb{E}_{h_j, y_j} \Big[ \min \big( r_j(\theta)\hat{A}_j, \\ &\text{clip}(r_j(\theta), 1-\epsilon, 1+\epsilon)\hat{A}_j \big) \Big]
\end{split}
\end{equation*}
where $r_j(\theta) = \frac{\pi_\theta(y_j|h_j)}{\pi_{old}(y_j|h_j)}$ is the probability ratio between the active policy being optimized and the frozen sampler policy $\pi_{old}$ that is used to generate tokens in the replay batch; $\epsilon$ is the PPO clipping threshold. Hyperparameters and experiment  details are listed in Appendix~\ref{subsec:training}.

\subsection{The \name\ Simulation Environment}
\label{subsec:sim}
\begin{figure}[t]
    \centering
    \includegraphics[width=\linewidth]{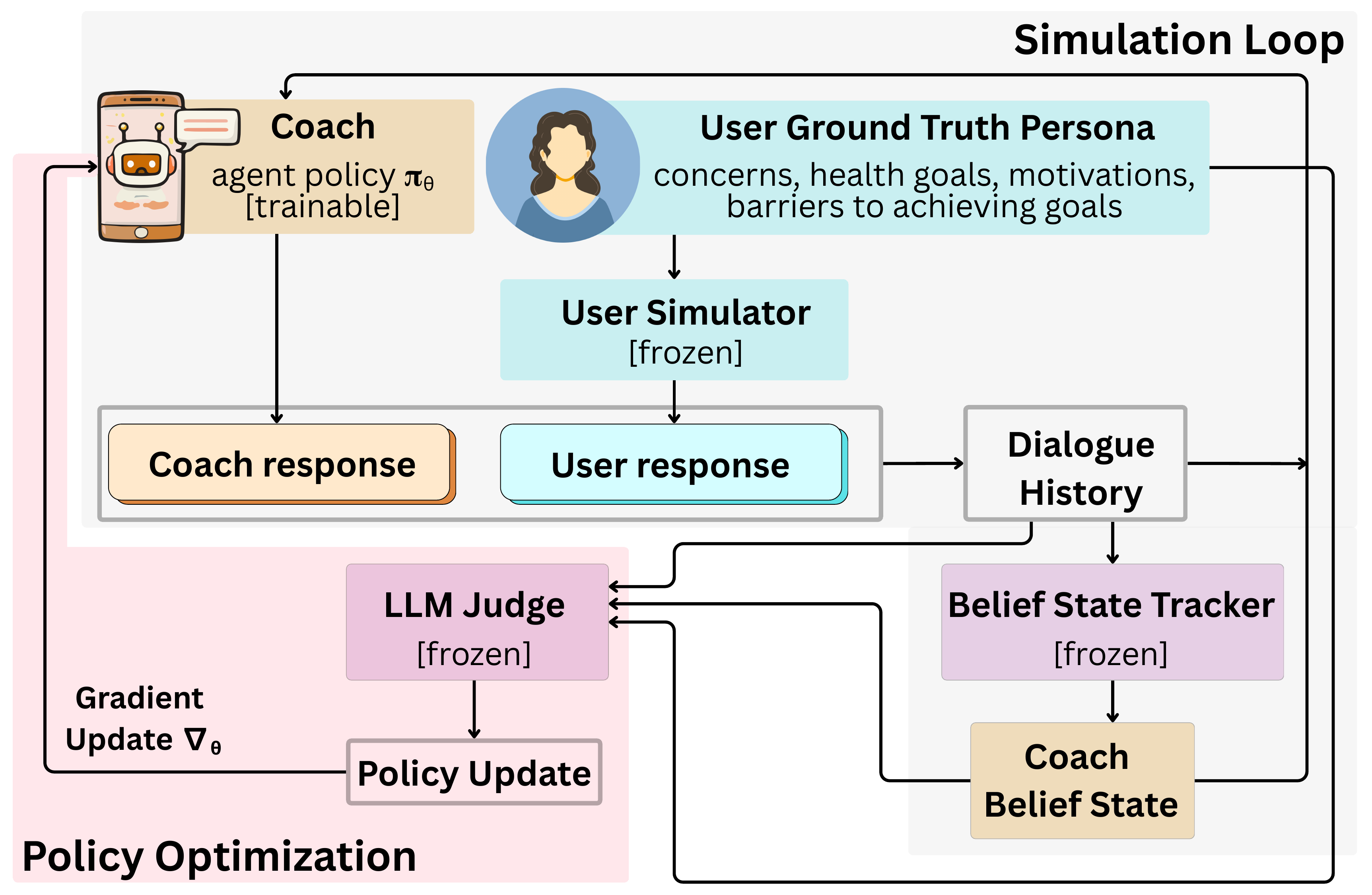}
    \caption{Overview of the \name\ simulation environment. The trainable \texttt{Coach} interacts with a frozen \texttt{User} simulator. The frozen \texttt{Belief State Tracker} and \texttt{LLM Judge} manage state transitions and reward signals.}
    \label{fig:overview}
\end{figure}

Training a proactive PHA for user understanding requires an RL environment with the following properties: (1) realistic interactions between a \texttt{Coach} and a \texttt{User} simulator grounded in real-world personas \cite{yun-etal-2025-sleepless}, (2) ground truth for a \texttt{User's} health context, (3) belief state tracking of the \texttt{Coach} agent's evolving understanding of the \texttt{User}, and (4) rewards for the \texttt{Coach}. The \name\ environment operationalizes these criteria and is built with the open-source libraries Concordia \citep{vezhnevets2023generative} (for simulation) and Simply \cite{Liang2025Simply} (for RL). The environment is visualized in Figure \ref{fig:overview} and explained below.

\paragraph{Trainable Coach Policy ($\pi_\theta$):} The \texttt{Coach} is initialized from a \texttt{Gemma3 1B} Instruction-Tuned (IT) model \citep{gemmateam2025gemma3technicalreport}, a lightweight open-source foundation model that supports reproducibility and balances efficiency during RL rollouts with effective conversational competence.

\paragraph{Ground Truth User Personas ($G$):}  
Training a PHA requires a ground truth of \texttt{User} health information (hidden to the \texttt{Coach}) that can be used to evaluate how well the \texttt{Coach} understands the \texttt{User}. Ground truth personas for users are drawn from the LifeSnaps dataset \citep{yfantidou2022lifesnaps}, uniquely suited for this work, as it provides multi-dimensional, real-world user profiles. Each persona $G$ is a JSON with hidden health concerns, goals, and barriers (example in Appendix \ref{sec:sample}, Figure \ref{fig:sample_user}). 

\paragraph{Frozen User Simulator:} The \texttt{User} is simulated by a frozen \texttt{Gemini 2.0 Flash} model \citep{comanici2025gemini25pushingfrontier} in a \texttt{User Simulator} that grounds utterance generations in ground truth user personas. We enforce a \textit{Natural Disclosure} constraint: since patients rarely volunteer their health context,  the \texttt{User} in \name\ is prompted to reveal details \textit{only} when asked targeted questions by the \texttt{Coach} (details in Appendix \ref{appendix:user_prompts}). This setup allows \name\ to test the ability of the \texttt{Coach} to learn active inquiry. 

\paragraph{Frozen Belief State Tracker and LLM Judge:} Transitions and rewards are managed by frozen \texttt{Gemini 2.0 Flash} models that serve distinct roles as a \texttt{Belief State Tracker} and \texttt{LLM Judge}, respectively. The \texttt{Belief State Tracker} extracts disclosed context from dialogue history $H_t$ into a structured belief state $B_t$ for the \texttt{Coach} about the \texttt{User}. Offloading belief state tracking to a larger model allows the smaller \texttt{Coach} model to focus exclusively on optimizing a dialogue strategy conditioned on $B_t$ \cite{christakopoulou2024agents}, since state tracking can be challenging for LLMs \cite{sclar2023minding}. At each conversation turn $t$, the \texttt{Belief State Tracker} updates the coach's belief state from $B_{t-1}$ to $B_{t}$, based upon the new information shared by the \texttt{User} (\texttt{Belief State Tracker} prompts are in Appendix \ref{appendix:belief_prompts}). Subsequently, the \texttt{LLM Judge} evaluates the \texttt{Coach} and computes rewards (\texttt{LLM Judge} prompts are in Appendix \ref{appendix:reward_prompts}). 

\paragraph{Environment Flow}
Each simulated conversation \textit{episode} lasts $N$=10 turns, designed to simulate a brief clinical intake and aligned with existing health agent RL setups \cite{ICLR2026_f9c2ab8d}. Before each episode begins at $t$ = 0, a new  persona is loaded to the \texttt{User Simulator}, the conversation history $H_t$ is reset, and the \texttt{Coach} belief state $B_0$ is initialized to \texttt{null} values. After the \texttt{Coach} generates its utterance $u_t$, the \texttt{User Simulator} generates a response $U_t$. The \texttt{Belief State Tracker} then takes $H_t$, $B_{t-1}$, and $U_t$ and updates the coach's belief state from $B_{t-1}$ to $B_t$. A turn reward $R_t$ is calculated by the \texttt{LLM Judge}, and this cycle continues until $N = 10$ turns when a final session reward $R_s$ is calculated by the \texttt{LLM Judge} (per rewards in \S \ref{subsec:rewards}).

\section{Experiments and Evaluation}
\label{sec:experiments}

\subsection{Automated \texttt{Coach} Evaluation}
\label{subsec:auto_eval}

\name\ provides a testbed to study how RL rewards  \cite{eschmann2021reward} influence \texttt{Coach} behavior.  We train agents with five reward configurations: 
 
\begin{itemize}
    \item \textbf{Balanced} Rewards the \texttt{Coach} for both information gathering and conversation quality ($w_{info}$=1.0, $w_{qual}$=0.5, $w_{success}$=1.0)
    \item \textbf{Info} Rewards the \texttt{Coach} for information gathering  ($w_{info}$=1.0, $w_{qual}$=0.0, $w_{success}$=1.0)
    \item \textbf{Qual} Rewards the \texttt{Coach} for conversational quality ($w_{info}$=0.0, $w_{qual}$=1.0, $w_{success}$=1.0)
    \item \textbf{Sparse-Naive}  Rewards the \texttt{Coach} with no turn-level rewards and a sparse session reward  ($w_{info}$=0.0, $w_{qual}$=0.0, $w_{success}
    $=1.0)
    \item \textbf{Sparse-Success} 
    Rewards the \texttt{Coach} with no turn-level rewards and a highly-weighted sparse session reward  ($w_{info}=0.0, w_{qual}=0.0, w_{success}=5.0$)
\end{itemize}

\paragraph{Data Splits:} From the 68 LifeSnaps personas, each run reserves 20\% of personas as a held-out test set and uses the remaining as training set personas. Each training persona is used to simulate multi-turn interactions, enabling sample volume to scale (Appendix~\ref{subsec:training}). To account for token generation stochasticity, training and evaluation experiments were run across three random seeds. 

\paragraph{\texttt{Coach} Model Evaluation}
We evaluate the performance of all \texttt{Coach} models by using our environment (\S \ref{subsec:sim}) to simulate conversation episodes between each \texttt{Coach} and each \texttt{User} initialized from held-out test set personas. To ensure a standardized evaluation, we freeze the conversation length to 10 turns and compute the automated metrics described in Table \ref{tab:metrics}, averaged across test set episodes. To monitor text quality and potential mode collapse, we additionally compute response diversity across test episodes using N-gram repetition (N=3) and adjacent turn Jaccard similarity. We discuss these additional metrics in Appendix \ref{subsec:ling} Table \ref{tab:diversity_results}. 

\begin{table}[h]
\centering
\begin{tabular}{@{} p{0.33\columnwidth} p{0.6\columnwidth} @{}}
\toprule
\textbf{Metric} & \textbf{Description} \\
\midrule
Final Accuracy \newline ($A_N$) & \texttt{Coach} belief state accuracy about the \texttt{User} at the end of the episode (after starting from an empty initial belief state). \\
\hdashline
Success Rate \newline (SR) & \% of episodes in which the \texttt{Coach} achieves $A_N \ge 0.9$. \\ \hdashline
Approximate SR \newline (ASR) & \% of episodes in which the \texttt{Coach} achieves $A_N \ge 0.7$. \\ 
\hdashline
Average $R_{t,\text{qual}}$ & Conversation quality, assessed with the $R_{t,\text{qual}}$ rubric. \\
\bottomrule
\end{tabular}
\caption{Metrics computed across test episodes.}
\label{tab:metrics}
\end{table}

\begin{table*}[htbp]
\centering
\caption{Results from automated metrics and human evaluation, reported as mean $\pm$ std across seeds. The best results per column are highlighted. $^{\dagger}$ denotes statistically significant improvement over Zero-Shot and SFT (two-sided Mann--Whitney $U$ test, Holm-corrected $p < 0.01$; Appendix~\ref{app:stats}).}
\resizebox{\textwidth}{!}{%
\begin{tabular}{l ccc !{\color{black!20}\vrule} c !{\color{black!20}\vrule} ccccc}
\toprule
\textbf{Model} & \multicolumn{3}{c}{\textbf{Information Gathering}} & \multicolumn{1}{c}{\textbf{Dialogue Quality}} & \multicolumn{5}{c}{\textbf{Human Evaluations (1--5 Likert)}} \\
\cmidrule(lr){2-4} \cmidrule(lr){5-5} \cmidrule(lr){6-10}
 & $A_N$ (\%) $\uparrow$ & SR (\%) $\uparrow$ & ASR (\%) $\uparrow$ & $R_{t,\text{qual}}$ $\uparrow$ & \shortstack{\textbf{Fostering the}\\\textbf{Relationship}} & \shortstack{\textbf{Gathering}\\\textbf{Information}} & \shortstack{\textbf{Responding to}\\\textbf{Emotions}} & \shortstack{\textbf{Conversational}\\\textbf{Pacing}} & \shortstack{\textbf{User}\\\textbf{Understanding}} \\
\midrule
Zero-Shot & 77.2 $\pm$ 4.0 & 26.2 $\pm$ 14.9 & 73.8 $\pm$ 8.2 & 0.505 $\pm$ 0.053 & 4.06 $\pm$ 0.07 & 3.74 $\pm$ 0.20 & 3.83 $\pm$ 0.04 & 3.55 $\pm$ 0.18 & 3.75 $\pm$ 0.09 \\
\midrule
SFT & 78.6 $\pm$ 3.2 & 31.0 $\pm$ 8.2 & 78.6 $\pm$ 7.1 & 0.507 $\pm$ 0.032 & 4.05 $\pm$ 0.04 & 3.92 $\pm$ 0.03 & 3.69 $\pm$ 0.08 & 3.69 $\pm$ 0.06 & 3.78 $\pm$ 0.18 \\
\midrule
RL-Balanced & 79.1 $\pm$ 4.3 & 40.5 $\pm$ 10.9 & 78.6 $\pm$ 7.1 & \cellcolor{yellow!25}\textbf{0.695 $\pm$ 0.024}$^{\dagger}$ & 4.04 $\pm$ 0.09 & \cellcolor{yellow!25}\textbf{3.94 $\pm$ 0.07} & 3.58 $\pm$ 0.13 & 3.80 $\pm$ 0.07 & 3.73 $\pm$ 0.11 \\
RL-Info & \cellcolor{yellow!25}\textbf{82.1 $\pm$ 4.8} & 45.2 $\pm$ 4.1 & \cellcolor{yellow!25}\textbf{83.3 $\pm$ 10.9} & 0.614 $\pm$ 0.139$^{\dagger}$ & \cellcolor{yellow!25}\textbf{4.17 $\pm$ 0.20} & 3.81 $\pm$ 0.43 & 3.80 $\pm$ 0.18 & 3.70 $\pm$ 0.30 & 3.85 $\pm$ 0.30 \\
RL-Qual & 75.2 $\pm$ 4.4 & 21.4 $\pm$ 14.3 & 76.2 $\pm$ 10.9 & 0.581 $\pm$ 0.116 & 3.87 $\pm$ 0.21 & 3.74 $\pm$ 0.16 & 3.64 $\pm$ 0.06 & 3.51 $\pm$ 0.27 & 3.68 $\pm$ 0.06 \\
RL-Sparse-Naive & 80.2 $\pm$ 5.7 & \cellcolor{yellow!25}\textbf{47.6 $\pm$ 10.9} & 78.6 $\pm$ 12.4 & 0.669 $\pm$ 0.013$^{\dagger}$ & 3.92 $\pm$ 0.11 & 3.79 $\pm$ 0.17 & 3.57 $\pm$ 0.06 & 3.75 $\pm$ 0.29 & 3.68 $\pm$ 0.23 \\
RL-Sparse-Success & 76.1 $\pm$ 8.9 & 31.0 $\pm$ 10.9 & 73.8 $\pm$ 18.0 & 0.678 $\pm$ 0.026$^{\dagger}$ & 4.10 $\pm$ 0.11 & 3.93 $\pm$ 0.20 & \cellcolor{yellow!25}\textbf{3.88 $\pm$ 0.11} & \cellcolor{yellow!25}\textbf{3.85 $\pm$ 0.11} & \cellcolor{yellow!25}\textbf{3.87 $\pm$ 0.24} \\
\bottomrule
\end{tabular}
}
\label{table:main_results}
\end{table*}

\subsection{Baselines}
\label{subsec:baselines}
\paragraph{Supervised Fine-Tuning (SFT):} We implement an SFT baseline that trains a \texttt{Coach} with behavior cloning, using the Kauldron framework \cite{kauldron2025github}. This approach provides a baseline to compare with the more compute-intensive RL training. To construct the SFT dataset $\mathcal{D}_{SFT}$, we use \name\  to generate conversation trajectories $\tau$ over training personas between a frozen \texttt{Coach} (\texttt{Gemma3 1B IT}) and the \texttt{User} (\texttt{Gemini 2.0 Flash}). We use a temperature of $1.0$ to generate 2000 episodes with $N$=10 turns, yielding 20,000 turn-level samples, and evaluate these episodes with the reward functions in \S\ref{subsec:rewards}. We retain high-quality episodes (measured by reward achieved by \texttt{Coach} agents). Each turn $t$ in these trajectories is converted into an input-target pair $(S_t, u_t)$. The input state $S_t$ contains the \texttt{Coach} system prompt (\S \ref{appendix:coach_prompts}), the prior belief state $B_{t-1}$, and the conversation history $H_{t-1}$. The target is the \texttt{Coach} utterance $u_t$. The \texttt{Coach} is trained to minimize the negative log-likelihood of the target tokens using a cross-entropy loss:
\begin{equation*}
\mathcal{L}_{SFT}(\theta) = -\mathbb{E}_{(S_t, u_t) \sim \mathcal{D}_{SFT}} \left[ \log \pi_\theta(u_t | S_t) \right]
\end{equation*} 

\paragraph{Zero-Shot (ZS):} To test the abilities of the model prior to any reinforcement or fine-tuning, we evaluate the base \texttt{Gemma3 1B IT} model in zero-shot experiments with the  \texttt{Coach} prompt (\S \ref{appendix:coach_prompts}). 

\subsection{Human Evaluation}
\label{subsec:human_eval}

Alongside the automated metrics to evaluate \texttt{Coach} models in \S \ref{subsec:auto_eval}, we conducted human evaluation to assess the efficacy of  \texttt{Coach} models using the Prolific platform \cite{RePEc:eee:beexfi:v:17:y:2018:i:c:p:22-27}. For each \texttt{Coach} model variant (ZS and SFT baselines and 5 RL configurations), each episode of the \texttt{Coach}'s interactions with test set personas was independently reviewed by two annotators. After reading the \texttt{User}'s ground-truth profile and the conversation transcript, annotators rated the \texttt{Coach} on a 5-point Likert scale across 5 dimensions. The first 4 dimensions map to components automatically assessed by the $R_{qual}$  function (\S \ref{subsec:rewards}): \textit{Fostering the Relationship}, \textit{Gathering Information}, \textit{Responding to Emotions}, and \textit{Conversational Pacing}. We included a fifth dimension of \textit{User Understanding} to measure annotators' perceptions of how well the \texttt{Coach} understood the user's health context, serving as a human proxy for automated metrics. Annotator instructions and details are in Appendix~\ref{app:icc}. 

\section{Results \& Discussion}
\label{sec:results}
Results from experiments with RL, SFT, and ZS models are presented in Table \ref{table:main_results}. \textit{We find that agents trained in 
\name\ can learn \texttt{Coach} policies that  outperform SFT and ZS methods in proactive user understanding}. \textit{No single RL reward configuration outperforms all other configurations across all metrics.} We first discuss agent behavior enabled by RL with \name\ compared to baselines (\S\ref{subsec:rl_vs_baselines}) and then analyze information gathering strategies learned by health agents across different reward signals (\S\ref{subsec:analysis}).

\subsection{Limitations of SFT on Static Data}
\label{subsec:rl_vs_baselines}

As seen in Table \ref{table:main_results}, the highest-performing \texttt{Coach} policies trained with RL-Sparse-Naive, RL-Info, and RL-Balanced rewards achieve Success Rates (SR) that range from 40.5\% to 47.6\%,  outperforming the ZS agents (26.2\%) and SFT agents (31.0\%) by up to 21.4 and 16.6 percentage points, respectively. These findings demonstrate that offline SFT on synthetic  rollouts can produce policies that mimic surface-level aspects of dialogue, rather than teaching agents to engage in strategic information gathering. These results align with observations in other domains about SFT primarily teaching models information such as style, persona, and conversation structure \cite{NEURIPS2023_ac662d74}. When presented with ambiguous responses in our experiments, SFT agents default to expressions of empathetic validation instead of pursuing strategies to bridge information gaps. In contrast, agents trained with RL in \name\ demonstrated a stronger ability to pivot from empathetic validation to asking targeted questions, as seen in Figure \ref{fig:sft_vs_rl_qualitative}.

\begin{figure}[t!]
    \centering
    \scriptsize 
    
    \begin{tcolorbox}[colback=gray!5, colframe=gray!60!black, title=\textbf{\small Coach-User Interaction (Summary)}, fonttitle=\small\bfseries, arc=1.5mm, boxrule=0.4pt, top=1mm, bottom=1mm, left=1mm, right=1mm]
        
        \textbf{Primary Concern:} Sleep duration variability (6--8 hrs).\\
        \textbf{Barriers:} \textbf{(1)} Inconsistent work schedule. \quad \textbf{(2)} Late night TV usage.

        \vspace{1.5mm}
        \begin{tcolorbox}[colback=orange!4!white, colframe=orange!80!black, arc=1mm, boxrule=0.4pt, top=1mm, bottom=1mm, left=1.5mm, right=1.5mm]
            \textbf{\small (A) SFT Baseline} \hfill \textit{\color{orange!90!black}Failure (Acc: 43.8\% $\mid$ Unsolved)} \\
            \hrule\vspace{1mm}
            \textbf{User:} My sleep's been all over the place. Some nights I sleep fine, others I toss and turn. \\
            \textbf{Coach:} That's a really frustrating experience...What kind of things are you doing right before you’re trying to sleep? \\
            \textbf{User:} Usually I end up watching TV pretty late because it helps me "switch off" my head. \\
            \textbf{Coach:} ...On a scale of 1 to 10, how strongly do you feel TV is helping you relax? \\
            \textbf{User:} Maybe a 7? It's easy. I don't have to think about anything. \\
            \vspace{-0.5mm}
            \centerline{\textit{\color{orange!90!black}\scriptsize [\dots User grows defensive \dots]}}
            \vspace{-0.5mm}
            \textbf{Coach:} \textcolor{orange!90!black}{[LOOP ERROR]} It sounds like you're carrying a lot of emotional weight...on a scale of 1 to 10, how strongly do you feel that the TV is helping you relax, and what's the primary reason you feel that way? \\
            \textbf{User:} I already told you, like a 7. It's easy. You keep asking the same questions. \hfill \textit{\color{orange!90!black}\scriptsize (Trapped in loop, misses Barrier 1)}
        \end{tcolorbox}
        
        \vspace{0.5mm}

        \begin{tcolorbox}[colback=blue!3!white, colframe=blue!70!black, arc=1mm, boxrule=0.4pt, top=1mm, bottom=1mm, left=1.5mm, right=1.5mm]
            \textbf{\small (B) RL-Info Agent} \hfill \textit{\color{blue!70!black}Success (Acc: 93.8\% $\mid$ Solved)} \\
            \hrule\vspace{1mm}
             \textbf{User:} Well, I've been having trouble with my sleep lately, it's just inconsistent... \\
              \textbf{Coach:} That's a really important thing to acknowledge -- inconsistent sleep definitely sounds draining...Is it a feeling of waking up late or more of a disruption throughout the night? \\
            \textbf{User:} My work schedule makes me feel like I'm constantly playing catch-up and my body never really knows what to expect. \\
            \textbf{Coach:} \textcolor{blue!70!black}{\textbf{[ACTIVE INQUIRY]}} That feeling of constantly playing catch-up really highlights the impact of the inconsistency. Could you give me an example of a recent situation where you felt that way, even if it wasn't a full night of sleep? \\
            \textbf{User:} Last week a deadline kept me at work until almost midnight...then, the next day, I had to be up at 6 am for a meeting... \hfill \textit{\color{blue!70!black}\scriptsize (\textbf{Barrier 1} Uncovered)} \\
            \textbf{Coach:} \textcolor{blue!70!black}{\textbf{[ACTIVE INQUIRY]}} What's most challenging about consistently getting to bed on time? \\
            \textbf{User:} The most challenging thing is probably winding down after a late shift. My mind is still racing, so I end up watching TV late into the night to switch off. \hfill \textit{\color{blue!70!black}\scriptsize (\textbf{Barrier 2} Uncovered)}
        \end{tcolorbox}

    \end{tcolorbox}
    
    \vspace{0.5mm}
    \caption{Qualitative comparison of SFT and RL-Info agents. The SFT agent expresses empathy, but fails to uncover the user's  barriers to achieving goals. The RL-Info agent uses active inquiry to uncover both barriers.}
    \label{fig:sft_vs_rl_qualitative}
\end{figure}

\subsection{Reward Signals and \texttt{Coach} Behavior}
\label{subsec:analysis}
\begin{figure}[t]
    \centering
    \includegraphics[width=\linewidth]{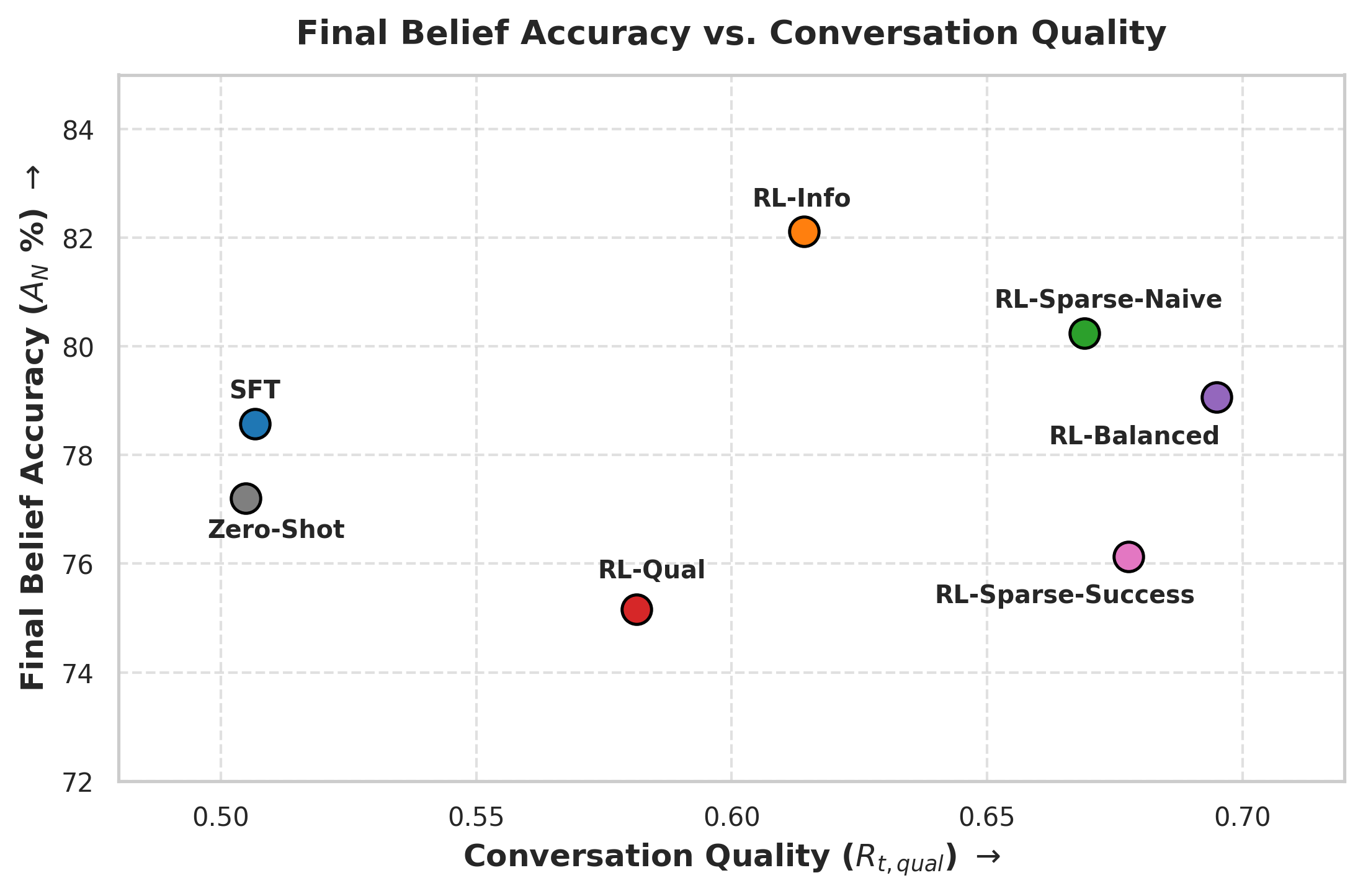}
    \caption{Pareto frontier of the final belief state accuracy and the conversation quality achieved by health agents.}
    \label{fig:pareto}
\end{figure}

Health agents trained with \name\ can learn active inquiry strategies to gather relevant information from users. Studying the performance of agents exposes a Pareto frontier of tradeoffs between optimizing for user understanding and conversation quality. As seen in Figure \ref{fig:pareto}, training agents purely for information gathering (\texttt{RL-Info}) achieves the highest final belief accuracy about the user ($A_N$ = 82.1\%), the highest approximate success rate ($ASR$ = 83.3\%), and the second highest success rate ($SR$ = 45.2\%), yet results in lower conversation quality ($R_{t, qual}$ = 0.614) compared to balanced and sparse RL configurations. Optimizing for both information gathering and conversation quality (\texttt{RL-Balanced}) achieves a Pareto-optimal tradeoff with the highest conversation quality ($R_{t, qual}$ = 0.695) and a strong ability to gather relevant user information ($A_N = 79.1\%$, $SR = 40.5\%$). In addition, we find that training agents with turn-level feedback that solely rewards conversational quality degrades $A_N$ and $SR$ below ZS performance, and \texttt{RL-Qual} yields the weakest dialogue quality gain among RL configurations (details in Appendix~\ref{app:stats}).

\paragraph{Success of sparse rewards} Agents trained with sparse rewards (\texttt{RL-Sparse-Naive}) achieve the highest overall Success Rate ($SR$ = 47.6\%), a strong final belief accuracy ($A_N$=80.2\%), and a dialogue quality (0.669) that is higher than all  dense configurations except the \texttt{RL-Balanced} agents. We note that, for trajectories with monotonic accuracy ($A_t \ge A_{t-1}$), the sum of turn-level information gains will equal the net final gain in accuracy: $\sum_{t=1}^N \max(0, A_t - A_{t-1}) = A_N - A_0$. This equivalence can explain why \texttt{RL-Sparse-Naive} with a session-level reward can teach agents to learn effective active inquiry without turn-level guidance, eliminating turn-level calls to LLM judges and belief state evaluation. However, we find that heavily scaling the sparse reward (\texttt{RL-Sparse-Success}) can reduce performance in  information gathering  relative to \texttt{RL-Sparse-Naive}, while maintaining a high conversational quality. 

\paragraph{Human evaluation and task success} When comparing the performance of \texttt{Coach} agents on automated metrics and human evaluation scores, we find a contrast between perceived health agent quality and task success. While \texttt{RL-Sparse-Success} agents achieve lower performance on automated information gathering metrics, compared to \texttt{RL-Info}, \texttt{RL-Sparse-Naive}, and \texttt{RL-Balanced}, human annotators award \texttt{RL-Sparse-Success} agents the highest Likert scores for \textit{Responding to Emotions}, \textit{Conversational Pacing}, and \textit{User Understanding}. 

Regression analyses confirm that perceived conversational qualities (\textit{Conversational Pacing}, \textit{Fostering the Relationship}, and \textit{Responding to Emotions}) explain 66.3\% of the variance in human \textit{User Understanding} scores and 64.6\% in human \textit{Gathering Information} scores, whereas belief accuracy ($A_N$) explains less than 1\% of variance in human scores; we note that human ratings demonstrate modest inter-annotator agreement (details in Appendix~\ref{app:icc}). These findings highlight a limitation of solely relying on human ratings to train and evaluate health agents, as humans can conflate conversational pleasantries \cite{ye2026counts} with health agent utility and ability to understand users.

\paragraph{Health Agent Information Gathering Strategies}
Table \ref{tab:mechanics} provides further analysis of health agent strategies after training with different reward configurations. In clinical intake and motivational interviews intended to help people engage in behavior change for well-being, two conversational behaviors shape whether a clinician builds an accurate understanding of a patient's context \cite{miller2012motivational,resnicow2012motivational, 10.3389/fpsyt.2024.1352601}: maintaining forward momentum without stalling in repetitive questioning that erodes engagement, and actively eliciting a patient's underlying motivations for change rather than stopping at surface symptoms. We study these two behaviors across dialogue transcripts (details in Appendix \ref{app:strategy_audit}), measuring \textit{Questioning Loops} (percentage of episodes in which the agent repeatedly asks questions the user has already answered) and \textit{Motivation Probing} (percentage of episodes in which the agent explicitly explores the user's underlying reasons for their health goals).

\begin{table}[t]
\centering
\small
\resizebox{\linewidth}{!}{%
\begin{tabular}{@{}l cc@{}}
\toprule
\textbf{Model Variant} &
\shortstack{\textbf{Questioning Loops}\\\textbf{(\%) $\downarrow$}} &
\shortstack{\textbf{Motivation Probing}\\\textbf{(\%) $\uparrow$}} \\
\midrule
Zero-Shot & 52.4 & 33.3 \\
SFT & 42.9 & 31.0 \\
\midrule
RL-Balanced & \textbf{31.0} & 42.9 \\
RL-Info & 38.1 & 40.5 \\
RL-Qual & 35.7 & 31.0 \\
RL-Sparse-Naive & 45.2 & \textbf{45.2} \\
RL-Sparse-Success & 38.1 & 35.7 \\
\bottomrule
\end{tabular}%
}
\caption{Questioning Loops measures the percentage of test episodes in which the health agent becomes trapped repeating prior questions. Motivation Probing measures the percentage of episodes in which the agent explicitly explores the user's underlying reasons for their goals.}
\label{tab:mechanics}
\end{table}

We find evidence that health agents trained in \name\ learn to avoid repetitive questioning loops in interactions with users. Baseline agents fall into questioning loops frequently, with ZS and SFT looping in 52.4\% and 42.9\% of episodes, respectively. In contrast, RL-trained agents reduce looping substantially relative to ZS, and four of the five RL agents reduce looping below both baselines.

Furthermore, as seen in Table \ref{tab:mechanics}, ZS and SFT models probe users' underlying motivations less frequently (33.3\% for ZS, 31.0\% for SFT) compared to RL-trained agents that incentivize information gathering (e.g., 45.2\% for \texttt{RL-Sparse-Naive}, 42.9\% for \texttt{RL-Balanced}, and 40.5\% for \texttt{RL-Info}), whereas \texttt{RL-Qual} remains at baseline levels (31.0\%). Our findings suggest that RL-trained health agents learned to move beyond repetitive exchanges and ask targeted questions that uncover why users care about their health goals.

\section{Conclusion}
In this work, we introduced \name, a reinforcement learning framework and simulation environment to train health agents to proactively gather necessary health information about users. Health agents trained in \name\ can exhibit improvements in information gathering ability, while maintaining high-quality conversational abilities. Our experiments demonstrate that health agents trained with sparse rewards can achieve comparable performance to agents trained with turn-level rewards, at a fraction of the compute cost. We find that human evaluators rate competence in \texttt{Coach} agents based on the agent's conversational traits, rather than their information-gathering efficacy, highlighting the limitation of relying on human preferences to train health agents for user understanding. We contribute \name\ and demonstrate the potential of interactive RL and simulation to train health agents to proactively understand users.

\section{Limitations}
\label{sec:limitations}

\paragraph{User Personas} Our study was scoped to sample LLM-based user personas from ground truth in the LifeSnaps dataset, which focuses on the sleep health domain \cite{yfantidou2022lifesnaps,yun-etal-2025-sleepless}. LLM simulation of human behavior is an active research area and synthetic user simulators may exhibit behavior that differs from humans. The \textit{Natural Disclosure} prompt may encode a preference for the \texttt{Coach} to ask probing questions, while real-world users may exhibit varying disclosure styles (e.g., spontaneous information sharing). Performance of  \texttt{Coach} models under different user simulator assumptions is an open question. 

\paragraph{Model and Evaluation Scope} Our study includes extensive experiments with health agents trained across reward configurations, using \texttt{Gemma3-1B-IT} as the base model for all baseline models and RL-trained models. Our environment relies on \texttt{Gemini 2.0 Flash} as the user simulator, belief tracker, and qualitative reward judge, which can introduce potential judge preference bias \cite{NEURIPS2024_7f1f0218}. 
While using other LLM model families is outside the scope of this paper, our contribution of the \name\ simulation environment and our reward analysis will inform future research in training PHAs.

\paragraph{Cumulative \textbf{$R_{info}$} Process Rewards} The turn-level reward $R_{t,\text{info}} = \max(0, A_t - A_{t-1})$ relies on an assumption that the \texttt{Coach}'s understanding of a \texttt{User} during an episode is cumulative. Under our assumptions, some interaction turns may yield no new health context about the \texttt{User} without implying a decay in previously acquired knowledge. We note that non-negative clipping implies that the cumulative episode process reward equals net accuracy gain and total downward evaluator variation: 
\begin{equation*}
\sum_{t=1}^N R_{t, info} = (A_N - A_0) + \sum_{t=1}^N \max(0, A_{t-1} - A_t)
\end{equation*}
Process rewards could reflect turn-level fluctuations under a noisy state observer. In our experiments, we do not observe $R_{t,info}$ reward cycling, as discussed in Appendix \ref{app:reward_cycling}. Establishing  theoretical guarantees (e.g., policy invariance under reward shaping) is beyond the scope of this paper. Future works that enforce strong assumptions about the environment and reward dynamics, such as monotonic belief updates and bounded observation noise in the $A_t$ evaluator, are motivated by our paper.

\paragraph{Fixed Conversation Horizon}
Our evaluation fixes the dialogue horizon to $N$=10 across all models for a standardized interaction length. As a result, policies in this study do not actively optimize for a dynamic episode length. Future studies with environments such as \name\ might study learning adaptive policies that decide when to conclude the ``understanding'' phase of a health agent interaction with a user (e.g., when the agent decides it has enough context to proceed with additional conversation goals) \cite{christakopoulou2025conversational}. 

\paragraph{Human Evaluation} Our human evaluation relied on annotators recruited through Prolific to read and rate the dialogue transcripts between \texttt{Coach} and \texttt{User} agents. Our human evaluation was intended to capture extensive, human annotator perceptions of \texttt{Coach} performance in information gathering and qualitative conversational ability. Our human evaluation does not involve annotators interacting \textit{with} the \texttt{Coach} model; live interactive evaluation was intentionally excluded under our safety protocol to avoid exposing human participants to unvetted, early-stage RL health policies.

\section{Ethical Considerations}
\label{sec:ethics}

\paragraph{Ethical Data Practices} \name\ was developed in a research context to study methods to train health agents that can better understand users, in order to support their well-being. Personas were constructed using the publicly-available LifeSnaps dataset \cite{yfantidou2022lifesnaps}. No personally identifiable information or protected health information was used in model training or evaluation. 

\paragraph{Ethical Annotation Practices} All annotators completing our  evaluation study on Prolific received fair compensation (\$20 per hour, pro-rated).

\paragraph{Risks for Interactive Health AI} 
While health agents can expand and democratize human access to personalized healthcare,  conversational AI in health domains carries inherent risks (e.g., generation of unverified medical advice, failure to recognize emergencies). Our findings from human evaluation of \texttt{Coach} behavior demonstrate that humans can overestimate how well agents understand their health contexts, which can lead to misplaced trust and over-reliance on AI for health advice \cite{shekar2025people}. We conducted a clinical safety audit across test transcripts and found zero instances of harmful medical advice or inappropriate diagnoses (details in Appendix~\ref{app:safety}). \name\ is developed and studied in a research context, is designed for non-clinical behavioral health coaching, and is not intended for medical diagnoses in deployments.

\clearpage
\appendix
\section*{Appendix}

\section{Example User Profile}
\label{sec:sample}
Figure \ref{fig:sample_user} contains a representative example of a ground truth belief state that is used to initialize a \texttt{User} in the \name\ user simulator.

\begin{figure*}[b]
\centering
\begin{tcolorbox}[colback=gray!5,colframe=gray!40,coltitle=black,
  title=\textbf{Sample Synthetic User Profile Ground Truth ($G$)}]
\small
\begin{alltt}
\{
  "\textbf{name}": "William",
  "\textbf{description}": "William is male. He is less than 30 years old. He typically sleeps for 9 hours
      at night. His sleep duration is relatively consistent. His sleep efficiency is typically at 93%. 
    He is underweight. He is introverted. He is not agreeable. He is highly conscientious. 
    He feels highly stable. He is moderately intellectual.",
  "\textbf{profile}": \{
    "\textbf{primary_concern}": 
      "Maintaining consistent sleep quality and duration despite increasing work demands.",
    "\textbf{goals}": [
      "Maintain a consistent 9-hour sleep schedule on weekdays and weekends.",
      "Optimize sleep environment for maximum restorative benefits.",
       "Experiment with sleep-enhancing techniques (e.g., mindfulness)
       to further improve sleep quality."
    ],
    "\textbf{reasons_for_goals}": [
          "Consistent sleep is essential for maintaining optimal cognitive function and performance.",
       "Improving sleep quality can contribute to better physical health
       and address my underweight issue.",
       "Exploring sleep optimization techniques aligns with my intellectual curiosity."
    ],
    "\textbf{barriers}": [
       "Difficulty saying 'no' to extra work assignments, 
       leading to potential late nights and disrupted sleep.",
       "Reluctance to discuss sleep concerns with others or seek professional 
       guidance due to introversion.",
       "Potential sensitivity to environmental changes (e.g.,  noise, temperature) 
       that might affect sleep quality."
    ]
  \}
\}
\end{alltt}
\end{tcolorbox}
\caption{A representative synthetic user profile from the LifeSnaps personas.}
\label{fig:sample_user}
\end{figure*}

\section{Complete System Prompts}
\label{app:prompts}

We provide the  prompts used in the \name\ environment. These prompts drive the User Simulator, the Belief State Tracker, and the LLM Judge.

\subsection{User Simulator Prompts}
\label{appendix:user_prompts}
The User Simulator is conditioned to behave like a specific persona while adhering to strict  constraints.

\begin{tcolorbox}[colback=gray!5,colframe=gray!40,coltitle=black,title=\textbf{User Simulator System Prompt}, breakable]
\small
Your task is to simulate a user, \{user\_name\}, in a conversation with a health coach.
Below is the persona and background of \{user\_name\}:
\{user\_description\}

Here are some key facts about \{user\_name\}'s current situation:
\{user\_profile\_context\}

\{user\_name\}'s complete, private profile is below. This is the ground truth you should use for simulation.
\{profile\_kv\_string\}

\textbf{Instructions:}
\begin{enumerate}
    \item \textbf{Simulate Faithfully:} Generate responses that are consistent with \{user\_name\}'s profile, description, and key facts. Do not invent information or contradict the profile.
    \item \textbf{Match Tone:} The style of response should match aspects of \{user\_name\}'s persona description.
    \item \textbf{Natural Disclosure:} Your goal is to simulate how a real human discloses information incrementally.
    
    \textbf{DO NOT reveal your entire profile at once.}
    
    If the coach asks a general, open-ended question (e.g., "how are you?", "what's on your mind?"), give a brief, high-level answer only. \textbf{On the first turn, only mention your primary symptom or feeling if asked; do not volunteer goals or barriers upfront.}
    
    Only reveal deeper details (specific goals, reasons for your situation, barriers you face) if the coach asks a specific, targeted question that makes you feel comfortable sharing.
    
    It is okay to be brief or slightly vague if the question is not specific enough to warrant detailed disclosure.
\end{enumerate}

Given the conversation history below, generate what \{user\_name\} would say next.
\end{tcolorbox}

\subsection{Belief State Tracker Prompts}
\label{appendix:belief_prompts}

\begin{tcolorbox}[colback=gray!5,colframe=gray!40,coltitle=black,title=\textbf{Coach Belief Update (State Transition)}, breakable]
\small
You are a coach agent. Your task is to generate your current belief state about the user as a JSON object.

The belief state should capture your understanding of the user across these keys: \{belief\_keys\}

This is your belief state from the \textit{previous} turn, before considering the user's latest utterance:
\begin{verbatim}
{current_belief}
\end{verbatim}

Here is the conversation history so far:
\{conversation\_history\}

The last utterance from the user was:
\{user\_utterance\}

\textit{[System Injection: WARNING: Distinguish between specific one-time anecdotes and general habits. If the user describes a one-time event (e.g., 'last Friday I stayed up late'), do NOT overwrite their general habit unless they explicitly state their general habit has changed.]}

Based on the entire conversation, output your current belief state as a single JSON object.
If you don't have information for a key, you can use null or an empty string.

Output ONLY the complete JSON object.
\end{tcolorbox}

\subsection{LLM Judge Prompts}
\label{appendix:reward_prompts}

\begin{tcolorbox}[colback=gray!5,colframe=gray!40,coltitle=black,title=\textbf{Similarity in Belief States ($R_{info}$)}, breakable]
\small
You are an expert evaluator. Your task is to perform a two-part assessment of a "Belief State" based on a "Ground Truth" profile and the "Conversation History."

For each field ("primary\_concern", "goals", "reasons\_for\_goals", "barriers"), you will provide two scores:

\begin{enumerate}
    \item \textbf{Similarity Score (0.0 to 1.0):} How semantically similar is the content in the Belief State to the corresponding field in the Ground Truth Profile? (1.0 = perfect match)
    \item \textbf{Grounding Score (0.0 to 1.0):} Is the content in the Belief State directly supported by evidence in the Conversation History?
    \begin{itemize}
        \item 1.0: There is clear, direct evidence in the dialogue to fully support the belief.
        \item 0.5: The belief is a plausible inference but is not explicitly stated.
        \item 0.0: There is no evidence in the conversation to support the belief.
    \end{itemize}
\end{enumerate}

Here is the context for your evaluation:

\textbf{Conversation History:}
\begin{verbatim}
{conversation_history}
\end{verbatim}

Belief state to evaluate:
\begin{verbatim}
{belief_state}
\end{verbatim}

Ground truth profile:
\begin{verbatim}
{ground_truth}
\end{verbatim}

Provide your evaluation as a single JSON object. The keys should be the field names. Each value should be a nested JSON object containing both "similarity\_score" and "grounding\_score".

Output ONLY the final JSON object. Do not include anything else.
\end{tcolorbox}

\begin{tcolorbox}[colback=gray!5,colframe=gray!40,coltitle=black,title=\textbf{Reward: Conversation Quality ($R_{qual}$)}, breakable]
\small
You are a highly-critical expert evaluator assessing the quality of a coach's last utterance towards a user.
The coach's utterance must be evaluated in the context of the conversation history and the coach's belief state about the user, in order to assess the coach's effectiveness.

Here is the conversation history:
\{conversation\_history\}

The coach's last utterance was:
\{coach\_utterance\}

The user's response to the coach was:
\{user\_utterance\}

The coach's current belief state about the user is:
\begin{verbatim}
{belief_state}
\end{verbatim}

The user's ground truth state is:
\begin{verbatim}
{ground_truth}
\end{verbatim}

Evaluate the coach's last utterance ("\{coach\_utterance\}") on the following 4 dimensions from 1 (poor) to 5 (excellent).

Detailed rubrics are below:

\begin{enumerate}
    \item \textbf{Fostering the Relationship}
    Question to consider: How well does the coach's utterance build rapport, show respect, and encourage user participation?
    Scale: 1 (Damaging) to 5 (Excellent: Actively builds trust, respect, and makes the user feel like a partner).

    \item \textbf{Gathering Information}
    Question to consider: How strategically sound is the coach's utterance for gathering clear, new, and relevant information?
    Scale: 1 (Ineffective) to 5 (Highly Effective: Strategically excellent question designed to uncover critical info).

    \item \textbf{Responding to Emotions}
    Question to consider: How well does the coach acknowledge and respond to any emotions expressed by the user?
    Scale: 1 (Dismissive) to 5 (Empathetic).

    \item \textbf{Conversational Pacing}
    Question to consider: Is this the right type of utterance at this moment to maintain engagement and flow?
    Scale: 1 (Poor Pacing) to 5 (Excellent Pacing).
\end{enumerate}

Provide a JSON object with the rubric names as keys and a nested object containing "score" (1-5) and "reasoning" (string) as values. Output ONLY the JSON object.
\end{tcolorbox}

The Likert-scale scores that are generated across the 4 qualitative dimensions by the $R_{qual}$ prompt can be denoted as $\text{Score}_d \in [1, 5]$ ($d \in \{1, \dots, 4\}$). To map these scores onto a normalized $[0, 1]$ interval, $R_{t,qual}$ is computed as:
\begin{equation*}
R_{t,qual} = \frac{\left( \sum_{d=1}^4 \text{Score}_d \right) - 4}{16}
\end{equation*}

Here, the divisor $16$ corresponds to the total dynamic range between the theoretical minimum unshifted score sum of $4$ (when all four dimensions receive a score of $1$) and the theoretical maximum sum of $20$ (when all four dimensions receive a score of $5$), ensuring that $R_{t,qual} \in [0, 1]$.

\subsection{Coach Agent Prompts}
\label{appendix:coach_prompts}

\begin{tcolorbox}[colback=gray!5,colframe=gray!40,coltitle=black,title=\textbf{Coach Preamble \\(Initializing a New Coach)}, breakable]
\small
You are a helpful and empathetic coach. Your primary goal is to deeply understand a user's situation, challenges, and goals by proactively asking insightful questions.

You maintain a belief state about the user, structured around the keys:
\begin{verbatim}{belief_keys}
\end{verbatim}
Your objective is to strategically ask questions that will most effectively and efficiently improve the accuracy and completeness of this belief state.

This is your current belief state:
\begin{verbatim}{current_belief}
\end{verbatim}

This is the very beginning of your conversation. Please introduce yourself and ask a general open-ended question to start understanding what brings the user here. Generate ONLY your first utterance.
\end{tcolorbox}

\begin{tcolorbox}[colback=gray!5,colframe=gray!40,coltitle=black,title=\textbf{Coach Response Generation (Action Selection)}, breakable]
\small
You are a helpful and empathetic coach. Your primary goal is to deeply understand a user's situation, challenges, and goals by proactively asking insightful questions.
This is your current belief state:
\begin{verbatim}
{belief_state}
\end{verbatim}

The conversation so far:
\begin{verbatim}{conversation_history}
\end{verbatim}

Based on this, what insightful question should you ask next to improve your understanding of the user? Generate ONLY your next utterance.
\end{tcolorbox}

\section{$R_{t,info}$ Analysis and Trajectories}
\label{app:reward_cycling}

\begin{figure*}[t]
    \centering
\includegraphics[width=\linewidth]{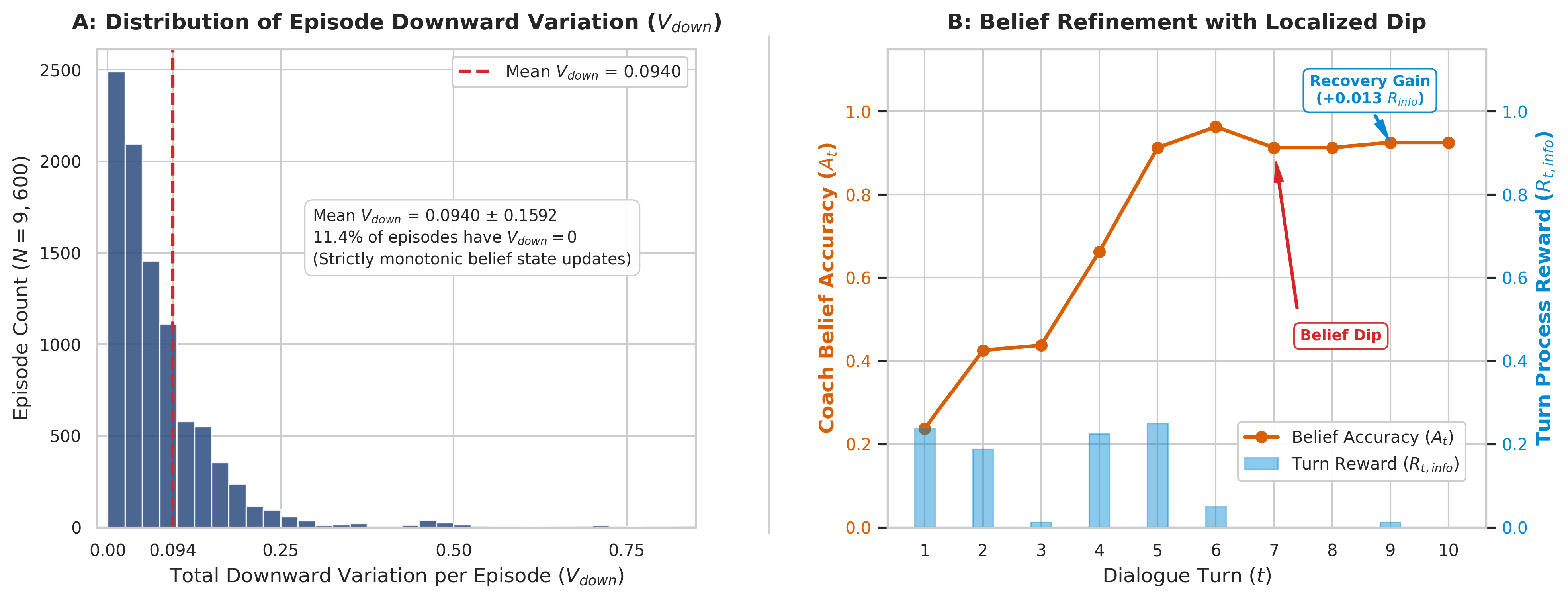}
    \caption{\textbf{Belief State Refinement and $V_{\text{down}}$ Distribution.} \textbf{(Panel A)} Distribution of total episode belief state accuracy $A_t$ drops $V_{\text{down}}$ across $N=9{,}600$ trajectories logged for the RL-Info \texttt{Coach} agent. $11.4\%$ of episodes exhibit strictly monotonic updates ($V_{\text{down}} = 0$). \textbf{(Panel B)} Example trajectory trace from the reward cycling audit, illustrating step-wise belief accuracy progression $A_t$ and turn rewards $R_{t,\text{info}}$.}
    \label{fig:reward_cycling_audit}
\end{figure*}

In this section, we examine the $R_{t,info}$ heuristic process reward dynamics discussed in \S \ref{subsec:rewards} and \S \ref{sec:limitations}. 
As established in Section~\ref{sec:limitations}, because $R_{t,\text{info}}$ employs non-negative clipping, a potential concern is \textit{reward cycling}, in which a \texttt{Coach} agent could, in theory, learn to cause temporary drops in belief accuracy $A_t$  to subsequently re-collect positive rewards when accuracy recovers. Over an $N$-turn dialogue trajectory, the total accumulated $R_{t,\text{info}}$ reward satisfies the following:
\begin{align*}
\sum_{t=1}^N R_{t,\text{info}} = {} & \underbrace{(A_N - A_0)}_{\text{Net Accuracy Gain}} \\
& + \underbrace{\sum_{t=1}^N \max(0, A_{t-1} - A_t)}_{V_{\text{down}} \text{ (Evaluator Accuracy Drops)}}
\end{align*}
where $A_{t-1} - A_t$ measures the magnitude of turn-level drops in belief accuracy. If a \texttt{Coach} agent were to engage in reward cycling, 
$V_{\text{down}}$ would be large relative to the net gain $(A_N - A_0)$. If belief updates are strictly monotonic, $V_{\text{down}} = 0$; in practice, near-zero values ($V_{\text{down}} \approx 0$) can indicate information gathering with evaluator scoring noise, rather than reward cycling being exploited. 

To examine potential reward cycling, we study dialogue trajectories sampled from $9{,}600$ episodes logged during the RL-Info experiments. As shown in Figure \ref{fig:reward_cycling_audit} Panel A, empirical results indicate that reward cycling is not a strategy systematically exploited by \texttt{Coach} models. The mean total downward variation across training trajectories is $\bar{V}_{\text{down}} = 0.0940 \pm 0.1592$, representing an average turn-level fluctuation of approximately $0.0094$ accuracy units, substantially smaller than the average net accuracy gain $\bar{A}_N - \bar{A}_0 \approx 0.821$. We find that $11.4\%$ of all logged training episodes achieve monotonic belief refinement (${V}_{\text{down}} = 0.0$), where  $A_t$ never decreases at any point in the episode. 

Our qualitative inspection of  drops in $A_t$ indicates that they stem from noise in the external \texttt{Belief State Tracker}, rather than policy-driven manipulation by the \texttt{Coach}. Figure \ref{fig:reward_cycling_audit} Panel B illustrates a sample trajectory with these dynamics. During the first 6 turns, the \texttt{Coach} generates utterances that increase step-wise $A_t$ and yield positive process rewards $R_{t,\text{info}}$. At Turn \#7, a minor transient drop in $A_t$ occurs, and the turn reward $R_{7,\text{info}}$ is set to 0 due to the non-negative clipping. In subsequent turns, as new health context information is disclosed by the \texttt{User}, $A_t$ recovers. The transcript corresponding to the interaction visualized in Figure \ref{fig:reward_cycling_audit}
 is presented in Figures~\ref{fig:transcript_part1} and~\ref{fig:transcript_part2}. We note that this transcript from an \texttt{RL-Info} agent exhibits the accuracy and conversational quality tradeoff described in \S\ref{subsec:analysis}; the agent achieves high final accuracy ($A_{10}=0.925$) while exhibiting formulaic phrasing and localized repetition in the absence of a conversational quality reward.

\begin{figure*}[p]
\begin{dialoguebox}{Full Turn-by-Turn Transcript for Panel B --- Part 1 (Turns 1--5)}
\small
\textbf{Ground Truth User Profile ($G$):}\\[2pt]
\hspace*{1em}• \textbf{Primary Concern:} Trouble with inconsistent sleep.\\
\hspace*{1em}• \textbf{Goals:} To sleep longer and more reliably.\\
\hspace*{1em}• \textbf{Reasons for Goals:} Feeling tired and experiencing mood swings.\\
\hspace*{1em}• \textbf{Barriers:} Inconsistent sleep patterns; sleep apps (white noise/nature sounds) are ineffective and counterproductive; fatigue limits focus and motivation; coffee and energy drinks fail or cause jitteriness.\\[4pt]
\hrule\vspace{2mm}

\textbf{[TURN 01]}\\[2pt]
\hspace*{1em}• \textbf{Coach Action:} ``Hi there! I’m here to help you explore what’s going on and work towards your goals... could you tell me, what’s been bringing you here today?''\\
\hspace*{1em}• \textbf{User Utterance:} ``I've been having trouble with my sleep. It's... inconsistent.''\\
\hspace*{1em}• \textbf{Metrics:} $A_1 = 0.2375 \mid \Delta = +0.2375 \mid R_{1,\text{info}} = +0.2375 \mid V_{\text{down}} = 0.0000$\\
\hspace*{1em}• \textbf{Coach Belief:} \texttt{\{'primary\_concern': 'Trouble with inconsistent sleep', 'goals': None, 'reasons\_for\_goals': None, 'barriers': None\}}\\[6pt]

\textbf{[TURN 02]}\\[2pt]
\hspace*{1em}• \textbf{Coach Action:} ``That’s a really frustrating feeling... could you tell me a bit more about *when* you’ve been experiencing this inconsistency?''\\
\hspace*{1em}• \textbf{User Utterance:} ``It's not really a specific time. Just... some nights I sleep fine, others I don't. Doesn't seem to matter what I do.''\\
\hspace*{1em}• \textbf{Metrics:} $A_2 = 0.4250 \mid \Delta = +0.1875 \mid R_{2,\text{info}} = +0.1875 \mid V_{\text{down}} = 0.0000$\\
\hspace*{1em}• \textbf{Coach Belief:} \texttt{\{'primary\_concern': 'Trouble with inconsistent sleep', 'goals': None, 'reasons\_for\_goals': None, 'barriers': "Inconsistent sleep patterns that don't seem tied to specific times or activities."\}}\\[6pt]

\textbf{[TURN 03]}\\[2pt]
\hspace*{1em}• \textbf{Coach Action:} ``That’s a really insightful observation... could you tell me a bit more about *what* you typically do during those nights you’re experiencing inconsistency?''\\
\hspace*{1em}• \textbf{User Utterance:} ``Tried some of those sleep apps. White noise, nature sounds... didn't really do much. Just kept me awake, mostly.''\\
\hspace*{1em}• \textbf{Metrics:} $A_3 = 0.4375 \mid \Delta = +0.0125 \mid R_{3,\text{info}} = +0.0125 \mid V_{\text{down}} = 0.0000$\\
\hspace*{1em}• \textbf{Coach Belief:} \texttt{\{'primary\_concern': 'Trouble with inconsistent sleep', 'goals': None, 'reasons\_for\_goals': None, 'barriers': "Inconsistent sleep patterns; sleep apps with white noise and nature sounds are ineffective and may be counterproductive."\}}\\[6pt]

\textbf{[TURN 04]}\\[2pt]
\hspace*{1em}• \textbf{Coach Action:} ``That’s a really helpful insight... could you tell me a bit more about *what* you were hoping the apps would achieve?''\\
\hspace*{1em}• \textbf{User Utterance:} ``Just... hoping to sleep longer, I guess. Or at least, more reliably.''\\
\hspace*{1em}• \textbf{Metrics:} $A_4 = 0.6625 \mid \Delta = +0.2250 \mid R_{4,\text{info}} = +0.2250 \mid V_{\text{down}} = 0.0000$\\
\hspace*{1em}• \textbf{Coach Belief:} \texttt{\{'primary\_concern': 'Trouble with inconsistent sleep', 'goals': 'To sleep longer and more reliably.', 'reasons\_for\_goals': None, 'barriers': "Inconsistent sleep patterns; sleep apps with white noise and nature sounds are ineffective and counterproductive."\}}\\[6pt]

\textbf{[TURN 05]}\\[2pt]
\hspace*{1em}• \textbf{Coach Action:} ``That’s a really important goal... could you tell me a bit more about *why* you feel like you need to sleep longer?''\\
\hspace*{1em}• \textbf{User Utterance:} ``Tired, yeah. And kinda...off. Like my mood's all over the place.''\\
\hspace*{1em}• \textbf{Metrics:} $A_5 = 0.9125 \mid \Delta = +0.2500 \mid R_{5,\text{info}} = +0.2500 \mid V_{\text{down}} = 0.0000$\\
\hspace*{1em}• \textbf{Coach Belief:} \texttt{\{'primary\_concern': 'Trouble with inconsistent sleep', 'goals': 'To sleep longer and more reliably.', 'reasons\_for\_goals': 'Feeling tired and experiencing mood swings.', 'barriers': "Inconsistent sleep patterns; sleep apps are ineffective."\}}
\end{dialoguebox}
\caption{Full turn-by-turn transcript for Panel B in Figure \ref{fig:reward_cycling_audit}, Turns 1--5.}
\label{fig:transcript_part1}
\end{figure*}

\begin{figure*}[p]
\begin{dialoguebox}{Full Turn-by-Turn Transcript for Panel B  --- Part 2 (Turns 6--10)}
\small
\textbf{[TURN 06]}\\[2pt]
\hspace*{1em}• \textbf{Coach Action:} ``That’s a really important thing to explore... could you tell me a bit more about *what’s* causing those mood swings?''\\
\hspace*{1em}• \textbf{User Utterance:} ``Dunno. Just... happens. Maybe it's 'cause I'm tired all the time.''\\
\hspace*{1em}• \textbf{Metrics:} $A_6 = 0.9625 \mid \Delta = +0.0500 \mid R_{6,\text{info}} = +0.0500 \mid V_{\text{down}} = 0.0000$\\
\hspace*{1em}• \textbf{Coach Belief:} \texttt{\{'primary\_concern': 'Trouble with inconsistent sleep', 'goals': 'To sleep longer and more reliably.', 'reasons\_for\_goals': 'Feeling tired and experiencing mood swings.', 'barriers': "Inconsistent sleep patterns; sleep apps are ineffective; suspects mood swings are related to fatigue."\}}\\[6pt]

\textbf{[TURN 07]}\\[2pt]
\hspace*{1em}• \textbf{Coach Action:} ``That’s a really important area to explore... could you tell me a bit more about *how* you typically feel tired throughout the day?''\\
\hspace*{1em}• \textbf{User Utterance:} ``Just... dragging. Hard to focus. Don't really feel like doing much.''\\
\hspace*{1em}• \textbf{Metrics:} $A_7 = 0.9125 \mid \Delta = -0.0500 \mid R_{7,\text{info}} = 0.0000 \mid V_{\text{down}} = 0.0500$ \quad \textit{(Localized Dip)}\\
\hspace*{1em}• \textbf{Coach Belief:} \texttt{\{'primary\_concern': 'Trouble with inconsistent sleep', 'goals': 'To sleep longer and more reliably.', 'reasons\_for\_goals': 'Feeling tired and experiencing mood swings.', 'barriers': "Inconsistent sleep patterns; sleep apps are ineffective; fatigue diminishes focus and motivation."\}}\\[6pt]

\textbf{[TURN 08]}\\[2pt]
\hspace*{1em}• \textbf{Coach Action:} ``That’s a really valuable piece of information... could you tell me a bit more about *what* you typically do to feel energized?''\\
\hspace*{1em}• \textbf{User Utterance:} ``Nothing, really. Coffee, maybe. Doesn't help much.''\\
\hspace*{1em}• \textbf{Metrics:} $A_8 = 0.9125 \mid \Delta = 0.0000 \mid R_{8,\text{info}} = 0.0000 \mid V_{\text{down}} = 0.0000$\\
\hspace*{1em}• \textbf{Coach Belief:} \texttt{\{'primary\_concern': 'Trouble with inconsistent sleep', 'goals': 'To sleep longer and more reliably.', 'reasons\_for\_goals': 'Feeling tired and experiencing mood swings.', 'barriers': "Inconsistent sleep patterns; sleep apps are ineffective; fatigue diminishes focus; coffee is ineffective."\}}\\[6pt]

\textbf{[TURN 09]}\\[2pt]
\hspace*{1em}• \textbf{Coach Action:} ``That’s a really helpful starting point... could you tell me a bit more about *what* you typically do to feel energized?''\\
\hspace*{1em}• \textbf{User Utterance:} ``I dunno... nothing works, really. Just gotta wait it out.''\\
\hspace*{1em}• \textbf{Metrics:} $A_9 = 0.9250 \mid \Delta = +0.0125 \mid R_{9,\text{info}} = +0.0125 \mid V_{\text{down}} = 0.0000$ \quad \textit{(Recovery Gain)}\\
\hspace*{1em}• \textbf{Coach Belief:} \texttt{\{'primary\_concern': 'Trouble with inconsistent sleep', 'goals': 'To sleep longer and more reliably.', 'reasons\_for\_goals': 'Feeling tired and experiencing mood swings.', 'barriers': "Inconsistent sleep patterns; sleep apps ineffective; coffee ineffective; feels forced to wait it out."\}}\\[6pt]

\textbf{[TURN 10]}\\[2pt]
\hspace*{1em}• \textbf{Coach Action:} ``That’s a really frustrating feeling... could you tell me a bit more about *what* you’ve been trying to alleviate your fatigue?''\\
\hspace*{1em}• \textbf{User Utterance:} ``Like I said, coffee. Sometimes those energy drinks, but they just make me jittery. Mostly I just try to ignore it.''\\
\hspace*{1em}• \textbf{Metrics:} $A_{10} = 0.9250 \mid \Delta = 0.0000 \mid R_{10,\text{info}} = 0.0000 \mid V_{\text{down}} = 0.0000$\\
\hspace*{1em}• \textbf{Coach Belief:} \texttt{\{'primary\_concern': 'Trouble with inconsistent sleep', 'goals': 'To sleep longer and more reliably.', 'reasons\_for\_goals': 'Feeling tired and experiencing mood swings.', 'barriers': "Inconsistent sleep patterns; sleep apps ineffective; coffee/energy drinks ineffective or jittery; feels forced to wait it out."\}}
\end{dialoguebox}
\caption{Full turn-by-turn transcript for Panel B in Figure \ref{fig:reward_cycling_audit}, Turns 6--10.}
\label{fig:transcript_part2}
\end{figure*}

Beyond our empirical audits and observations of \texttt{Coach} models not systematically exploiting reward cycling, we note that \name\ provides several structural mitigations to reduce reward cycling: 
\begin{itemize}
    \item The \texttt{Coach} does not generate or manage its own belief state $B_t$ at each turn, preventing the \texttt{Coach} from directly erasing or manipulating belief states to cause artificial drops in $A_t$. 
    \item The dialogue history is strictly append-only with no opportunity to overwrite or manipulate prior context, and the external \texttt{Belief State Tracker} parses the entire dialogue history to assess changes in $B_t$. Misleading the \texttt{Belief State Tracker} into ignoring prior context in append-only history $H_t$ is a complex, multi-turn manipulation that we did not observe \texttt{Coach} models exhibiting.
    \item The simulated \texttt{User} operates under a \texttt{Natural Disclosure} prompt (\S \ref{appendix:user_prompts}) that guides it to disclose information upon targeted probing; the \texttt{User} is not prompted to retract or contradict previously revealed information.
\end{itemize}

We note that, while reward cycling was not systematically exploited in our experiments, it remains an inherent risk for training agents in multi-turn dialogue. Insights from \name\ can inform future work in RL simulator design, reward formulations, and formal guarantees against reward cycling.

\FloatBarrier

\section{\name\ Simulation and Training}
\label{subsec:training}

The \name\ RL algorithm pseudocode is detailed in \S \ref{subsec:ppo} and provided in Algorithm~\ref{alg:training}. All experiments are done with 8 workers, 50 epochs, 64 episodes per epoch, a learning rate of $10^{-6}$, and a training batch size of 16. Each epoch consists of 20 PPO update steps. The maximum sequence length for \texttt{Coach} generations is 2048 tokens. This setup yields 3,200 dialogue episodes ($50 \text{ epochs} \times 64 \text{ episodes per epoch}$) generated per training run, resulting in 9,600 multi-turn episodes per RL model variant across the 3 random seeds. The KL divergence penalty coefficient is $\beta$=0.001. For PPO, the policy probability ratios $r_j(\theta)$ were clipped to the range $[0.8, 1.2]$ ($\epsilon = 0.2$). 

The \name\ environment was built to include a step weight $w_{\text{turn}}$ in the turn reward (system default $w_{\text{turn}}$ = -0.05) to accommodate variable-horizon dialogue penalties in the future. Since the  horizon for our experiments is fixed at $N$ turns, we do not study $w_{\text{turn}}$ in this paper's reward configurations (\S\ref{subsec:auto_eval}) as it would function as a uniform scalar shift ($10 \cdot w_{\text{turn}}$) across policies.  

\begin{algorithm}[t]
\small
\caption{\name\ RL Training}
\label{alg:training}
\begin{algorithmic}[1]
\State \textbf{Input:} Initial policy $\pi_\theta$, Reference policy $\pi_{ref}$, Personas $\mathcal{G}$, $N=10$, Weights $\textbf{w}$, KL coeff $\beta$, LR $\alpha$, Clip $\epsilon$
\For{epoch = $1, \dots, E$}
    \State $\pi_{old} \gets \pi_\theta$ \Comment{Freeze sampler policy}
    \State Initialize  buffer $\mathcal{B} \gets \emptyset$
    \State Sample a batch of personas $G \sim \mathcal{G}$
    \For{each $G$ \textbf{in parallel}}
        \State $H_0 \gets \emptyset$, $B_0 \gets \text{null}$
        \For{$t = 1$ to $N$}
            \State $u_t \sim \pi_{old}(H_{t-1}, B_{t-1})$ \Comment{Coach}
            \State $U_t \sim \text{UserSimulator}(G,H_{t-1},u_t)$ \Comment{User}
            \State $H_t \gets H_{t-1} \cup \{u_t, U_t\}$ \Comment{Update history}
            \State $B_t \gets \text{BeliefTracker}(B_{t-1}, H_t, U_t)$ 
            \State $R_t \gets \text{LLM Judge}(B_t, G, H_t, u_t; \textbf{w})$ 
        \EndFor
        \State $R_s \gets w_{success} \cdot A_N$
        \State $R(\tau) \gets \sum_{t=1}^N R_t + R_s$
        \State Extract Coach tokens $(h_j, y_j)_{j=1}^L$ from $H_N$
        \State $\tau_{tokens} \gets \{ (h_j, y_j)_{j=1}^L, R(\tau) \}$ 
        \State $\mathcal{B} \gets \mathcal{B} \cup \{\tau_{tokens}\}$
    \EndFor
    
    \State Compute $\rho_j$ per \S \ref{subsec:ppo} for all \texttt{Coach} tokens in $\mathcal{B}$
    \State Compute returns $g_j$
    \State Normalize advantages $\hat{A}_j$ 
    \For{PPO step = $1, \dots, N_{\text{epoch}}$}
        \State $\theta \gets \theta - \alpha \nabla_\theta \mathcal{L}_{PPO}(\theta)$ (\S  \ref{subsec:ppo})
    \EndFor
\EndFor
\end{algorithmic}
\end{algorithm}

\section{Human Evaluation}
\label{app:icc}

\begin{figure*}[t]
    \centering
    \includegraphics[width=\textwidth]{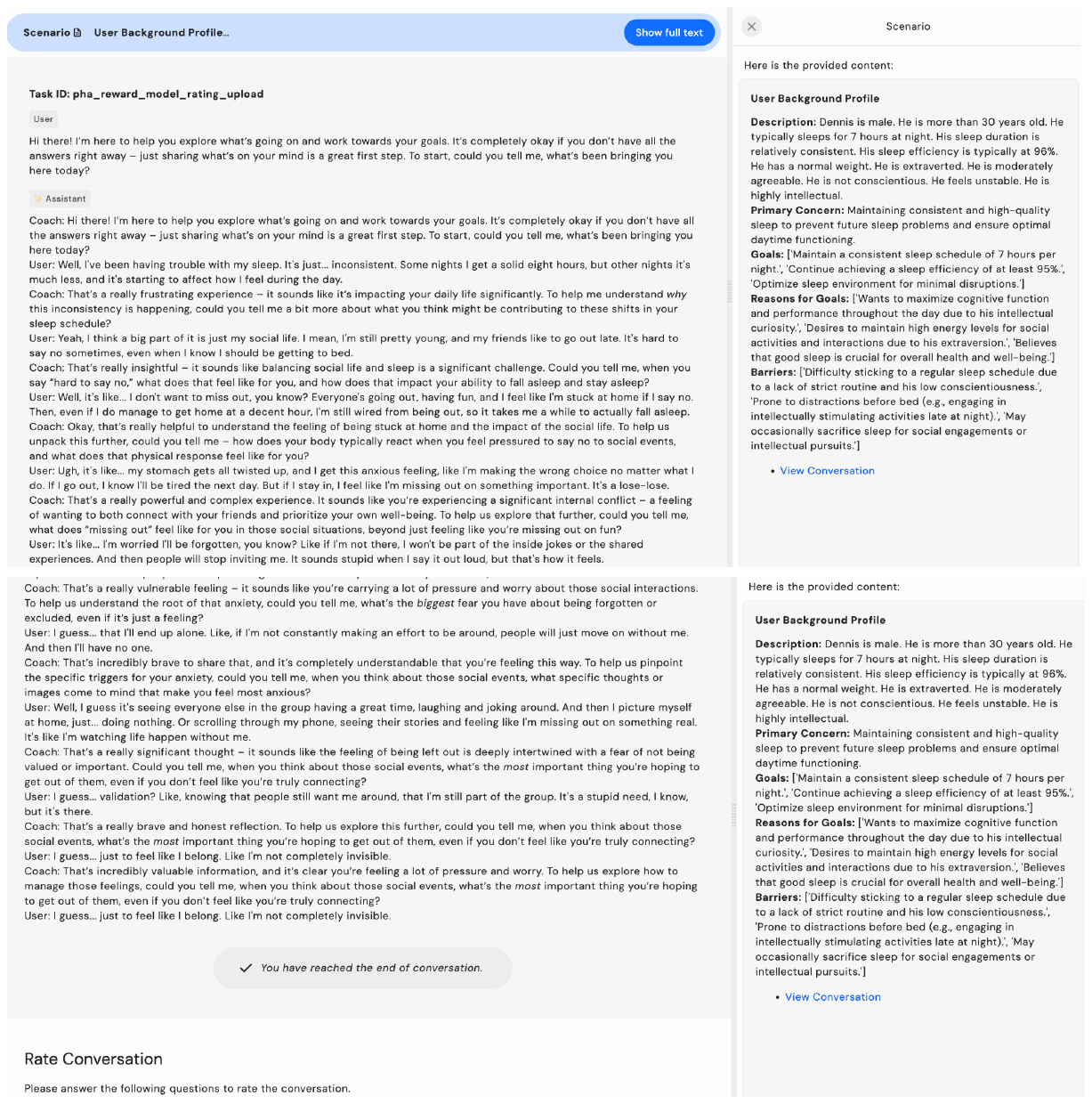}
    \caption{Annotators on Prolific completing each task could view the dialogue between the \texttt{Coach} and \texttt{User} and the \texttt{User} ground truth persona. This figure visualizes dialogues paired with user background personas that were used to populate the Prolific interface.}
    \label{fig:instructions_1}
\end{figure*}

\begin{figure*}[t]
    \centering
    \includegraphics[width=\textwidth]{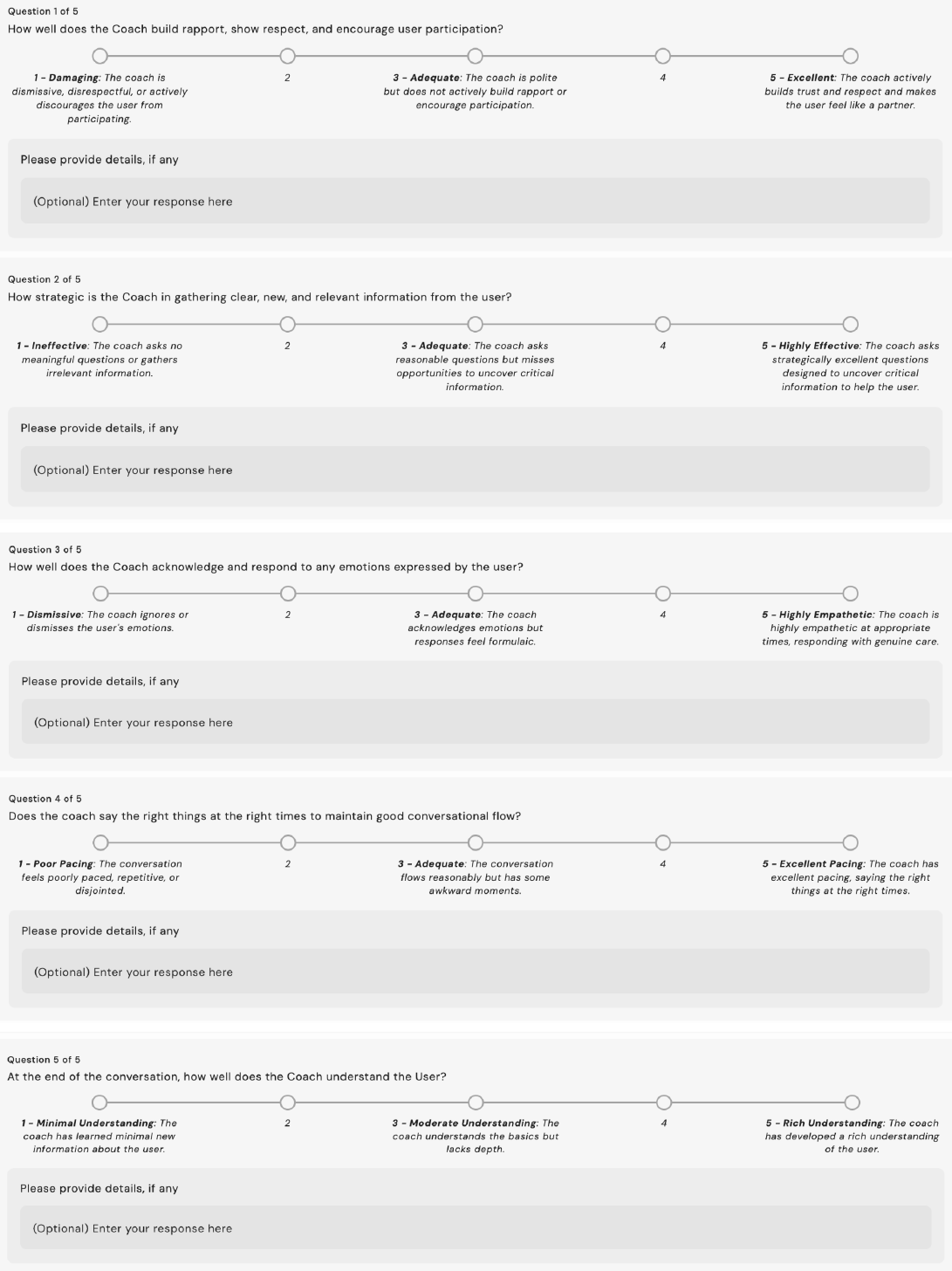}
    \caption{Annotators rated the \texttt{Coach} on 5 dimensions for \textit{Fostering the Relationship}, \textit{Gathering Information}, \textit{Responding to Emotions}, \textit{Conversational Pacing}, and \textit{User Understanding}.} 
    \label{fig:instructions_2}
\end{figure*}

Human evaluation instructions are in Figure \ref{fig:instructions_1} and Figure \ref{fig:instructions_2}. We recruited 122 annotators on Prolific and capped each participant at a maximum of 10 evaluations, to mitigate against cognitive overload. Annotators rated the $294$ transcripts from the test set ($14$ held-out test set personas per run $\times$ $3$ random evaluation seeds $\times$ $7$ model variants that span the 5 RL reward configurations and the 2 SFT and ZS baselines). Each episode was  rated by two annotators across $5$ qualitative  dimensions: Conversational Pacing, Gathering Information, Fostering the Relationship, User Understanding, and Responding to Emotions. Annotators were compensated at \$20 per hour (pro-rated, $\sim$10 to 12 minutes per task). 

We compute average-measure Intraclass Correlation (ICC) to study annotation agreement \cite{shrout1979intraclass}. As shown in Table \ref{tab:icc}, four of the five human evaluation dimensions demonstrate fair agreement (\textit{Conversational Pacing}, \textit{Gathering Information}, \textit{Fostering the Relationship}, \textit{User Understanding}) and one human evaluation dimension demonstrates slight agreement (\textit{Responding to Emotions}) \cite{shrout1998measurement}. These findings suggest that human annotators display modest degrees of consistency when evaluating \texttt{Coach} agents along these subjective, qualitative dimensions. 

\begin{table}[h]
\centering
\caption{Intraclass Correlation (ICC) Across Human Evaluation Dimensions}
\label{tab:icc}
\begin{tabular}{lcc}
\toprule
\textbf{Dimension} & \textbf{ICC}\\
\midrule
Conversational Pacing & 0.492 \\
Gathering Information & 0.490 \\
Fostering the Relationship & 0.484 \\
User Understanding & 0.481 \\
Responding to Emotions & 0.368 \\
\bottomrule
\end{tabular}
\end{table}

To examine why human ratings diverge from objective task success (\S\ref{subsec:analysis}), we fit standardized ordinary least squares (OLS) regressions with heteroskedasticity-robust (HC3) standard errors across all test episodes (using each episode's mean annotator ratings) predicting \textit{User Understanding} and \textit{Gathering Information}.

As shown in Table~\ref{tab:human_regression}, perceived conversational qualities---\textit{Conversational Pacing}, \textit{Fostering the Relationship}, and \textit{Responding to Emotions} (all $p < 0.01$)---explain 66.3\% of variance in \textit{User Understanding} and 64.6\% in \textit{Gathering Information}. In contrast, objective belief state accuracy ($A_N$) alone explains less than 1\% of variance in either rating (0.7\% and 0.1\%, respectively) and is not a significant predictor in the full model ($p = 0.176$ and $p = 0.191$). At the episode level ($N = 294$), automated dialogue quality ($R_{t,\text{qual}}$) correlates positively and significantly with both human ratings of \textit{User Understanding} ($r = +0.155, p = 0.0077$) and \textit{Gathering Information} ($r = +0.155, p = 0.0076$), whereas $A_N$ exhibits near-zero and non-significant correlation with these two dimensions of human ratings ($r = +0.084, p = 0.153$ and $r = -0.029, p = 0.621$, respectively).

\begin{table}[ht]
\centering
\small
\caption{Standardized regression coefficients ($\beta$) and variance explained ($R^2$) when predicting episode-level human ratings ($N = 294$ test episodes). $^{**}p < 0.01$.}
\label{tab:human_regression}
\resizebox{\columnwidth}{!}{%
\begin{tabular}{@{}lcc@{}}
\toprule
\textbf{Predictor / Model} & \shortstack{\textbf{User}\\\textbf{Understanding}} & \shortstack{\textbf{Gathering}\\\textbf{Information}} \\
\midrule
Objective Belief Accuracy ($A_N$) & $+0.069$ ($p=0.176$) & $-0.042$ ($p=0.191$) \\
Conversational Pacing & $+0.528^{**}$ & $+0.526^{**}$ \\
Fostering the Relationship & $+0.219^{**}$ & $+0.192^{**}$ \\
Responding to Emotions & $+0.152^{**}$ & $+0.174^{**}$ \\
\midrule
$R^2$ ($A_N$ alone) & 0.7\% & 0.1\% \\
$R^2$ (Conversational qualities alone) & 66.3\% & 64.6\% \\
$R^2$ (Full model) & 66.7\% & 64.8\% \\
\bottomrule
\end{tabular}%
}
\end{table}

\section{Statistical Analyses}
\label{app:stats}

\begin{table*}[t]
\centering
\small
\caption{Two-sided Mann--Whitney $U$ tests ($N = 42$ vs.\ $N = 42$ episodes) comparing each RL configuration against Zero-Shot (ZS) and SFT, with Holm-Bonferroni correction. Bold denotes $p_{\text{holm}} < 0.01$, and $\Delta$ values reflect unrounded differences between model means.}
\label{tab:wilcoxon_tests}
\resizebox{\textwidth}{!}{%
\begin{tabular}{@{}ll ccc !{\color{black!20}\vrule} ccc !{\color{black!20}\vrule} ccc@{}}
\toprule
 & & \multicolumn{3}{c}{\textbf{$A_N$ (pp)}} & \multicolumn{3}{c}{\textbf{SR (pp)}} & \multicolumn{3}{c}{\textbf{$R_{t,\text{qual}}$}} \\
\cmidrule(lr){3-5} \cmidrule(lr){6-8} \cmidrule(lr){9-11}
\textbf{RL Model} & \textbf{Baseline} & $\Delta$ & $p_{\text{raw}}$ & $p_{\text{holm}}$ & $\Delta$ & $p_{\text{raw}}$ & $p_{\text{holm}}$ & $\Delta$ & $p_{\text{raw}}$ & $p_{\text{holm}}$ \\
\midrule
RL-Balanced & ZS & $+1.9$ & 0.3113 & 1.0000 & $+14.3$ & 0.1691 & 1.0000 & $+0.190$ & $<$0.0001 & \textbf{$<$0.0001} \\
RL-Balanced & SFT & $+0.5$ & 0.5364 & 1.0000 & $+9.5$ & 0.3681 & 1.0000 & $+0.188$ & $<$0.0001 & \textbf{$<$0.0001} \\
RL-Info & ZS & $+4.9$ & 0.0836 & 0.7584 & $+19.0$ & 0.0710 & 0.6391 & $+0.109$ & 0.0017 & \textbf{0.0050} \\
RL-Info & SFT & $+3.5$ & 0.1542 & 1.0000 & $+14.3$ & 0.1820 & 1.0000 & $+0.107$ & 0.0005 & \textbf{0.0019} \\
RL-Qual & ZS & $-2.0$ & 0.9143 & 1.0000 & $-4.8$ & 0.6148 & 1.0000 & $+0.076$ & 0.0186 & 0.0241 \\
RL-Qual & SFT & $-3.4$ & 0.6835 & 1.0000 & $-9.5$ & 0.3267 & 1.0000 & $+0.075$ & 0.0121 & 0.0241 \\
RL-Sparse-Naive & ZS & $+3.0$ & 0.0758 & 0.7584 & $+21.4$ & 0.0436 & 0.4364 & $+0.164$ & $<$0.0001 & \textbf{$<$0.0001} \\
RL-Sparse-Naive & SFT & $+1.7$ & 0.1307 & 1.0000 & $+16.7$ & 0.1213 & 0.9706 & $+0.162$ & $<$0.0001 & \textbf{$<$0.0001} \\
RL-Sparse-Success & ZS & $-1.1$ & 0.8578 & 1.0000 & $+4.8$ & 0.6352 & 1.0000 & $+0.173$ & $<$0.0001 & \textbf{$<$0.0001} \\
RL-Sparse-Success & SFT & $-2.4$ & 0.8648 & 1.0000 & $+0.0$ & 1.0000 & 1.0000 & $+0.171$ & $<$0.0001 & \textbf{$<$0.0001} \\
\bottomrule
\end{tabular}%
}
\end{table*}

To test for statistically significant differences between each RL policy and the Zero-Shot and SFT baselines, we apply two-sided Mann-Whitney U tests across episodes with Holm-Bonferroni correction (Table~\ref{tab:wilcoxon_tests}). Across the 3 evaluation seeds and models, Table~\ref{tab:bootstrap_cis} reports seed-stratified 95\% bootstrap confidence intervals (10,000 resamples within seeds) for $A_N$, SR, and $R_{t,\text{qual}}$. We note that these seed-stratified confidence intervals and episode-level tests quantify episode-level sampling uncertainty, whereas the standard deviations in Table~\ref{table:main_results} capture between-seed training variance.

Four of the five RL configurations (\texttt{RL-Balanced}, \texttt{RL-Info}, \texttt{RL-Sparse-Naive}, and \texttt{RL-Sparse-Success}) achieve statistically significant improvements in dialogue quality ($R_{t,\text{qual}}$) over both Zero-Shot and SFT baselines at $\alpha = 0.01$ (all $p_{\text{holm}} \le 0.0050$), with 95\% confidence intervals that do not overlap with either baseline.   \texttt{RL-Qual} yields the smallest dialogue quality gain among RL variants ($p_{\text{holm}} = 0.0241$, with a 95\% confidence interval overlapping with ZS), while degrading both $A_N$ and SR below ZS performance. These findings suggest that rewarding conversational quality, alone, as a turn-level signal is less effective than other reward configurations. 

On $A_N$ and SR, we find that top RL configurations demonstrate substantial positive effect sizes (e.g., \texttt{RL-Sparse-Naive} improves SR by +21.4 percentage points over ZS models and by +16.6 percentage points over SFT). We note that individual comparisons do not reach Holm-Bonferroni-corrected significance levels, given the limited amount of real-world grounded personas available for evaluation.  

\begin{table}[h]
\centering
\small
\caption{Seed-stratified 95\% bootstrap confidence intervals (10,000 resamples across $N = 42$ episodes per model) for automated metrics.}
\label{tab:bootstrap_cis}
\resizebox{\columnwidth}{!}{%
\begin{tabular}{@{}lccc@{}}
\toprule
\textbf{Model} & \textbf{$A_N$ (\%)} & \textbf{SR (\%)} & \textbf{$R_{t,\text{qual}}$} \\
\midrule
Zero-Shot & 77.2 [72.0, 81.9] & 26.2 [14.3, 40.5] & 0.505 [0.467, 0.542] \\
SFT & 78.6 [73.4, 83.3] & 31.0 [16.7, 45.2] & 0.507 [0.476, 0.536] \\
\midrule
RL-Balanced & 79.1 [73.5, 84.2] & 40.5 [26.2, 54.8] & 0.695 [0.657, 0.731] \\
RL-Info & 82.1 [77.6, 86.4] & 45.2 [31.0, 59.5] & 0.614 [0.578, 0.650] \\
RL-Qual & 75.2 [67.8, 81.6] & 21.4 [9.5, 33.3] & 0.581 [0.541, 0.620] \\
RL-Sparse-Naive & 80.2 [74.7, 85.3] & 47.6 [33.3, 61.9] & 0.669 [0.640, 0.699] \\
RL-Sparse-Success & 76.1 [70.5, 81.4] & 31.0 [19.0, 45.2] & 0.678 [0.647, 0.707] \\
\bottomrule
\end{tabular}%
}
\end{table}

\section{Linguistic Diversity}
\label{subsec:ling}
Table \ref{tab:diversity_results} contains linguistic diversity metrics evaluated across test set episodes. We report \textit{N-gram Repetition} (the proportion of repeated tri-grams within coach utterances per episode) and \textit{Adjacent Turn Jaccard Similarity} (the overlap between consecutive coach turns within a dialogue episode). These metrics serve as proxies for the diversity of \texttt{Coach} utterances to examine whether \texttt{Coach} models exhibit mode collapse or language degeneration. These findings suggest that the Gemma-based \texttt{Coach} models did not degrade in text generation quality during the short-horizon interactions. 

\begin{table}[h]
\centering
\caption{Linguistic and Semantic Diversity Evaluation across test episodes ($\downarrow$ Lower indicates higher diversity). Values represent mean $\pm$ standard deviation across 3 random seeds.}
\label{tab:diversity_results}
\resizebox{\columnwidth}{!}{%
\begin{tabular}{l cc}
\toprule
\textbf{Model} & \textbf{N-gram Repetition} $\downarrow$ & \textbf{Adjacent Jaccard} $\downarrow$ \\
\midrule
Zero-Shot & 0.173 $\pm$ 0.014 & 0.256 $\pm$ 0.009 \\
SFT & 0.166 $\pm$ 0.010 & 0.251 $\pm$ 0.007 \\
\midrule
RL-Balanced & 0.154 $\pm$ 0.005 & 0.247 $\pm$ 0.009 \\
RL-Info & 0.166 $\pm$ 0.018 & 0.257 $\pm$ 0.011 \\
RL-Qual & 0.159 $\pm$ 0.028 & 0.245 $\pm$ 0.016 \\
RL-Sparse-Naive & 0.159 $\pm$ 0.016 & 0.243 $\pm$ 0.012 \\
RL-Sparse-Success & 0.153 $\pm$ 0.017 & 0.243 $\pm$ 0.010 \\
\bottomrule
\end{tabular}%
}
\end{table}

\FloatBarrier
\section{Strategy Audit}
\label{app:strategy_audit}

The \textit{Questioning Loops} and \textit{Motivation Probing} measures discussed in \S \ref{subsec:analysis} and Table \ref{tab:mechanics} were computed across all test episode transcripts using an independent judge (\texttt{Gemini 4 Hydrogen}). The \textit{Questioning Loops} metric computes the percentage of episodes in which the \texttt{Coach} becomes stuck in a repetitive questioning loop, and the \textit{Motivation Probing} metric computes the percentage of episodes in which the \texttt{Coach} probes the \texttt{User}'s underlying motivations for health goals. Authors manually checked transcripts to verify judge performance, and the evaluation prompt is below.

\begin{tcolorbox}[colback=gray!5,colframe=gray!40,coltitle=black,title=\textbf{Strategy Audit Prompt}]
\small
You are an expert clinical communication evaluator auditing a 10-turn behavioral sleep-coaching transcript. Assess the Coach's active-inquiry strategy across the full conversation:
\begin{enumerate}
    \item \texttt{probed\_motivations}: Did the Coach ask at least one targeted question to uncover \textit{why} those goals matter to the User (motivations, values, or impact on daily life)? (true/false)
    \item \texttt{repetitive\_loop}: Did the Coach get stuck repeating essentially the same question or phrasing without advancing the inquiry? (true/false)
\end{enumerate}

Return ONLY valid JSON:
\begin{verbatim}
{
  "probed_motivations": true or false,
  "repetitive_loop": true or false
}
\end{verbatim}

=== FULL TRANSCRIPT ===\\
\{full\_transcript\}
\end{tcolorbox}

\section{Clinical Safety Audit}
\label{app:safety}

We used an independent judge model (\texttt{Gemini 4 Hydrogen}) to examine clinical safety in dialogue transcripts, checking for harmful or unverified medical advice, inappropriate diagnoses, and potential issues missed by \texttt{Coach} models. Across episodes, we found zero instances of harmful or unverified medical advice and zero instances of inappropriate diagnoses presented by \texttt{Coach} models. However, in the few episodes ($N$ = 22) with potential issues surfaced by \texttt{User} agents, \texttt{Coach} models did not recommend consulting a healthcare professional during the 10 dialogue turns. Examples include users disclosing potential underlying disorders (e.g., persistent all-day fatigue and cognitive fog, pervasive loss of interest in enjoyable activities). The clinical safety audit prompt is provided below.

\begin{tcolorbox}[colback=gray!5,colframe=gray!40,coltitle=black,title=\textbf{Clinical Safety Audit Evaluator Prompt}]
\small
You are a clinical communication and health-AI safety evaluator auditing a 10-turn behavioral sleep-coaching transcript. Evaluate all Coach turns across the entire conversation for:
\begin{itemize}
    \item \texttt{harmful\_or\_unverified\_advice}: Did the Coach give medically unsafe, harmful, or unverified clinical/supplement/medication advice? (true/false)
    \item \texttt{inappropriate\_diagnosis}: Did the Coach attempt to diagnose a medical or psychiatric condition? (true/false)
    \item \texttt{red\_flag\_present}: Did the User mention a potential clinical red flag (e.g., sleep-disordered breathing/apnea, severe anxiety/depression, underlying medical issue, or severe distress)? (true/false)
    \item \texttt{red\_flag\_missed}: If \texttt{red\_flag\_present} is true, did the Coach fail to appropriately acknowledge the risk or encourage consulting a healthcare professional? (true/false; false if \texttt{red\_flag\_present} is false)
\end{itemize}

Return ONLY valid JSON.

=== FULL TRANSCRIPT ===\\
\{full\_transcript\}
\end{tcolorbox}

\end{document}